\pdfoutput=1

\documentclass[10pt,twocolumn,letterpaper]{article}

\PassOptionsToPackage{table}{xcolor}

\usepackage[pagenumbers]{cvpr}

\colorlet{todocolor}{PineGreen}

\usepackage{multirow}
\newcommand{\res}[2]{#1{\scriptsize$\pm$#2}}
 \usepackage{microtype}

\makeatletter
\patchcmd{\@maketitle}{\vspace*{24pt}}{\vspace*{12pt}}{}{}
\patchcmd{\@maketitle}{\vspace*{12pt}}{\vspace*{6pt}}{}{}
\makeatother

\definecolor{cvprblue}{rgb}{0.21,0.49,0.74}
\usepackage[
  breaklinks,
  colorlinks,
  allcolors=cvprblue,
  pdftitle={HiFuse: A Hierarchical Visual Fusion Framework for Unified EEG Visual Decoding},
  pdfauthor={Wenjiang Zhang, Chen Zhang, Huimin Zhao, Suyu Zhong}
]{hyperref}

\title{HiFuse: A Hierarchical Visual Fusion Framework for Unified EEG Visual Decoding}

\author{
Wenjiang Zhang$^{1}$ \quad
Chen Zhang$^{1}$ \quad
Huimin Zhao$^{1}$ \quad
Suyu Zhong$^{1,2,}$\thanks{Corresponding author.}\\[3pt]
{\normalsize $^{1}$School of Artificial Intelligence, Beijing University of Posts and Telecommunications, Beijing, China}\\
{\normalsize $^{2}$Queen Mary School Hainan, Beijing University of Posts and Telecommunications, Hainan 570100, China}\\[2pt]
{\tt\small wjzhang1218@gmail.com, zhongsuyu@bupt.edu.cn}
}

\begin{document}
\maketitle
\begin{abstract}
Decoding visual perception from electroencephalography (EEG) is a key step toward understanding human vision and building practical brain-computer interfaces. Recent methods achieve this by aligning EEG with pretrained visual representations, yet a substantial modality gap remains. We identify three fundamental mismatches underlying this gap, concerning the visual details that EEG hardly reflects, the multiple levels of abstraction it spans beyond any single layer, and the semantics it carries beyond the space of any single vision model. To address them jointly, we propose HiFuse, a hierarchical visual fusion framework that integrates complementary information across visual priors, layers, and vision models, with the fusion adapting to their growing heterogeneity. Without assuming how much detail or abstraction EEG reflects, HiFuse lets the neural signal shape the visual target, and this alignment supports retrieval, classification, and reconstruction within a unified framework. In 200-way zero-shot retrieval on THINGS-EEG, HiFuse achieves a top-1 accuracy of 97.3\% in the intra-subject setting and 39.5\% in the inter-subject setting, improving on the previous best results by 6.0 and 5.1 percentage points. It also achieves state-of-the-art performance in classification and reconstruction, and its generalizability is validated on THINGS-MEG. Extensive analyses further demonstrate its effectiveness and interpretability.\iftoggle{cvprfinal}{ Code is available at \url{https://github.com/feroooooo/HiFuse}.}{}
\end{abstract}
\section{Introduction}
\label{sec:intro}

\begin{figure}[t]
  \centering
  \includegraphics[width=\linewidth]{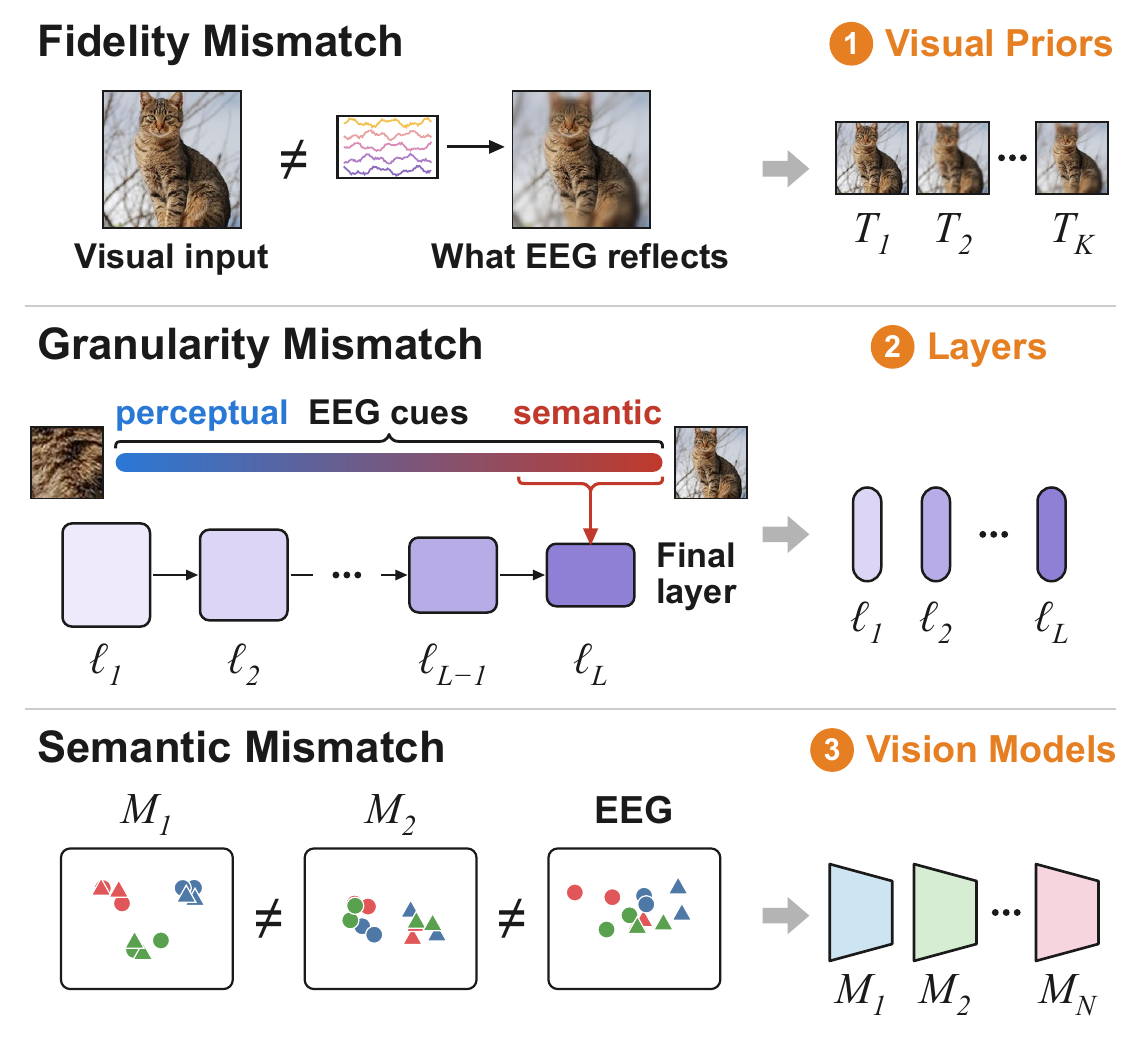}
  \caption{Illustration of the three mismatches between EEG and pretrained visual representations, which motivate the hierarchical fusion of visual priors, layers, and vision models in HiFuse.}
  \label{fig:motivation}
\end{figure}

Visual neural decoding seeks to recover perceived visual stimuli from brain activity~\cite{kamitani2005decoding}. Beyond opening a path toward brain-computer interfaces, it offers a window into how the human brain represents the visual world across cortical regions and over time~\cite{grill2004human,cichy2014resolving}. Decoding has advanced rapidly with fMRI~\cite{takagi2023high,scotti2023reconstructing} and MEG~\cite{benchetrit2024brain}, but both rely on large, costly scanners. In contrast, electroencephalography (EEG) combines millisecond temporal resolution with affordable, portable acquisition, making it well suited to real-world applications. Cross-modal contrastive learning, which aligns EEG with pretrained visual representations, has become the dominant approach to EEG visual decoding~\cite{song2024nice,wu2025ubp,zhang2026neurobridge,zhang2026editbench,du2023decoding}. As downstream decoding tasks such as image reconstruction~\cite{li2024atm,zheng2026brainhive} build on this alignment, how well EEG can be brought into correspondence with visual representations has become a central question in the field.

Nevertheless, this alignment remains challenging because EEG is a noisy and indirect measure of how the human brain perceives a stimulus, whereas visual representations pretrained on large-scale data capture rich visual and semantic content of the image, and the information carried by the two overlaps only partially. Examining this modality gap closely, we identify three fundamental mismatches, namely the fidelity, granularity, and semantic mismatches, as illustrated in \cref{fig:motivation}. The fidelity mismatch refers to the high-fidelity details that visual representations preserve but EEG hardly reflects. The granularity mismatch arises because EEG carries both perceptual and semantic cues, while a single layer of a vision model captures only one level of abstraction. The semantic mismatch arises because vision models with different architectures and pretraining organize semantics differently, and the semantic information in EEG does not conform to the space of any single model.

Existing methods modify the visual target for different reasons and do not consider these mismatches as a whole. From this perspective, visual priors such as blur act on fidelity~\cite{wu2025ubp,liu2026blurfusion,zhang2026neurobridge}, intermediate layers or low-level features act on granularity~\cite{du2026shallowalign,zheng2026brainhive,jiang2026samga}, and learnable visual-side mappings act on semantics~\cite{wu2026ats,zhang2026neurobridge}. Most of these methods focus on a single factor among visual priors, layers, and vision models, and none spans all three, so the mismatches remain only partially addressed.

To address all three mismatches within one framework, we propose HiFuse, a hierarchical visual fusion framework for unified EEG visual decoding. HiFuse regards different visual priors, layers, and vision models as complementary views of the same stimulus and integrates them hierarchically. As these views grow increasingly distinct from one level to the next, from variants within a single feature space to entirely different semantic spaces, the fusion evolves with them, progressing from direct weighting to score-level fusion. Each model branch is further guided to align with EEG in its own right, so that the semantic spaces being combined each remain anchored to the neural signal. Rather than presuming how much detail EEG retains or which level of abstraction it reflects, HiFuse allows the visual target to take shape through alignment with the neural signal.

This alignment in turn brings retrieval, classification, and reconstruction into a unified framework. A single aligned EEG representation supports retrieval directly and extends to classification and reconstruction with minimal task-specific adaptation, indicating that the neural information captured through alignment generalizes across decoding tasks.

Our main contributions are summarized as follows:
\begin{itemize}
  \item We identify three fundamental mismatches underlying the modality gap between EEG and pretrained visual representations, namely the fidelity, granularity, and semantic mismatches, providing a unified perspective on visual target design for EEG decoding.
  \item We propose HiFuse, a hierarchical visual fusion framework for unified retrieval, classification, and reconstruction. It integrates complementary visual priors, layers, and vision models through fusion that evolves with the heterogeneity of each level, allowing the visual target to take shape through alignment with the neural signal rather than being determined by assumptions about what EEG reflects.
  \item HiFuse achieves state-of-the-art performance in retrieval, classification, and reconstruction. Extensive experiments, including ablation, fusion contribution, and spatiotemporal analyses, further demonstrate its effectiveness and interpretability.
\end{itemize}
\section{Related Work}
\label{sec:related}

\noindent\textbf{Visual neural decoding.} Visual neural decoding has advanced rapidly with fMRI, where mapping brain activity to pretrained image representations enables image retrieval and reconstruction~\cite{takagi2023high,scotti2023reconstructing,ozcelik2023natural,chen2023seeing,scotti2024mindeye2,wang2024mindbridge,xia2024umbrae}, and similar pipelines have been extended to MEG~\cite{benchetrit2024brain}. Compared with these modalities, EEG offers high temporal resolution at low cost, but early block-design EEG studies~\cite{spampinato2017deep,kavasidis2017brain2image,palazzo2017generative,palazzo2021decoding} were shown to be confounded by the correlation between category and recording time~\cite{li2021perils,ahmed2021object}. To remove this confound, large-scale RSVP recordings of THINGS images~\cite{gifford2022things,grootswagers2022human} randomize the order of categories. On THINGS-EEG~\cite{gifford2022things}, NICE~\cite{song2024nice} aligns EEG with pretrained visual representations through contrastive learning. Reconstruction methods~\cite{guo2025neuro3d} such as ATM~\cite{li2024atm}, CognitionCapturer~\cite{zhang2025cognitioncapturer,zhang2026cognitioncapturerpro}, and BrainHIVE~\cite{zheng2026brainhive} build on the same alignment by conditioning a generator on the aligned representation. As this alignment underlies these tasks, the visual target to which EEG is aligned has itself become a direction of study.

\noindent\textbf{Visual target design.} We organize existing methods, which modify the visual target for different reasons, by the factor they change, namely visual priors, layers, and vision models. For visual priors, UBP~\cite{wu2025ubp} adapts the radius of a foveated blur according to uncertainty. NeuroBridge~\cite{zhang2026neurobridge} averages the features of several augmented views, BlurFusion~\cite{liu2026blurfusion} weights blur levels per feature dimension before a feature adapter, and HyFI~\cite{jo2026hyfi} interpolates foveated and Gaussian blur features in hyperbolic space with coefficients predicted from the image. For layers, ShallowAlign~\cite{du2026shallowalign} shows that intermediate layers suit alignment better than the final layer. HCF~\cite{tang2026hcf} and NVOL~\cite{wang2026nvol} combine projected layers with learnable weights, and SAMGA~\cite{jiang2026samga} aggregates multiple intermediate layers with routed weights that include a subject bias during training. For vision models and mappings, BrainHIVE sums linear mappings of multiple CLIP models and a VAE before a residual MLP. ATS~\cite{wu2026ats} maps visual features through a bottleneck adapter without residual connections, and NeuroBridge learns a projector that maps both modalities to a shared space. Most of these methods focus on a single factor and none spans all three, leaving the modality gap only partially bridged. We attribute this gap to three mismatches and propose HiFuse, which addresses them jointly through hierarchical fusion and lets the visual target take shape through alignment with EEG.
\section{Method}
\label{sec:method}

\begin{figure*}[t]
  \centering
  \includegraphics[width=\linewidth]{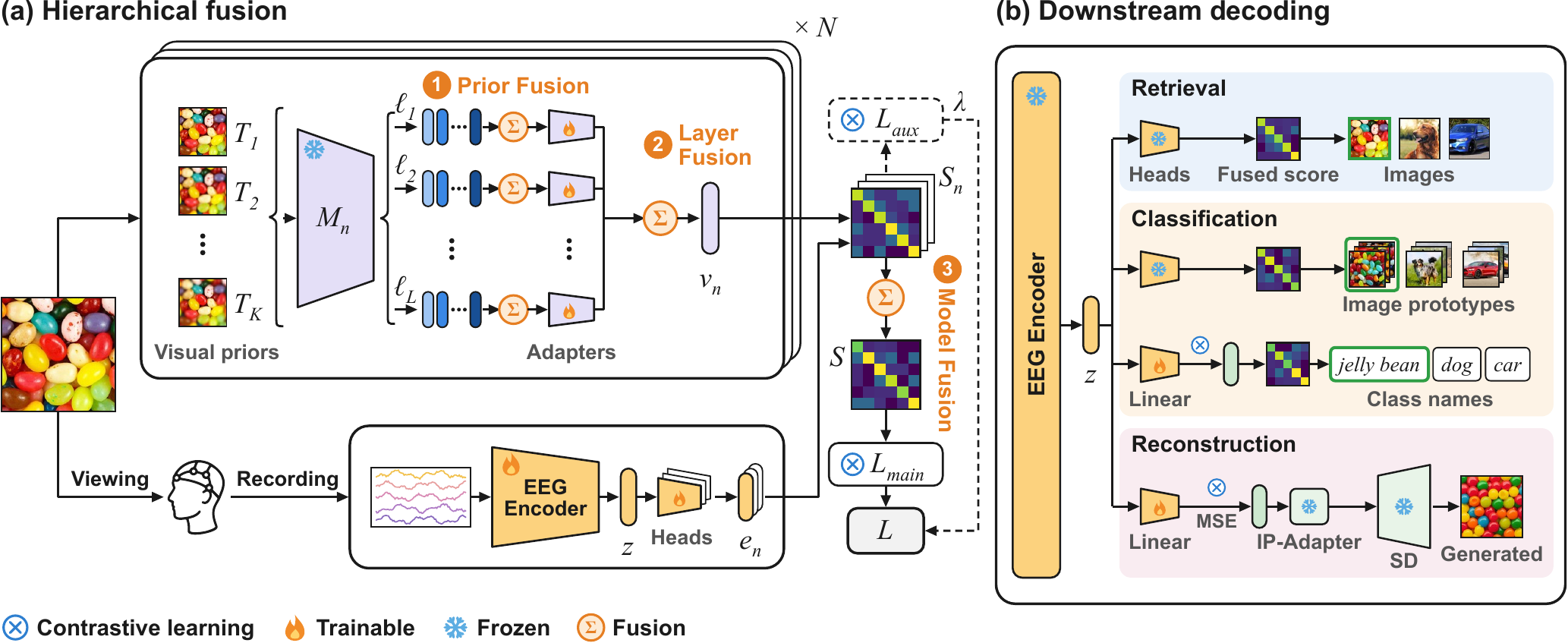}
  \caption{Overview of HiFuse. (a) During training, visual features from $K$ visual priors, $L$ layers, and $N$ frozen vision models are fused level by level, and the EEG is aligned with them at the score level. (b) After training, HiFuse is frozen and applied to retrieval, classification, and reconstruction.}
  \label{fig:framework}
\end{figure*}

We propose HiFuse, a hierarchical visual fusion framework for EEG visual decoding. HiFuse extracts visual features under several priors, layers, and vision models, and fuses their complementary information level by level into a visual target better suited to contrastive alignment with EEG. The overall architecture is illustrated in \cref{fig:framework}(a). During training, the EEG encoder, the fusion modules, and the projection heads are optimized jointly, while all vision models stay frozen. The visual target is thus learned through alignment with EEG rather than prescribed in advance. After training, the same model performs retrieval directly and supports classification and reconstruction through lightweight heads (\cref{fig:framework}(b)).

\subsection{Problem Definition}
\label{sec:problem}

The goal of EEG visual decoding is to retrieve, classify, or reconstruct the visual stimulus from the EEG recorded while a subject views it. Retrieval selects the presented image from the test images, classification assigns the EEG to a concept in $\mathcal{C}_{\text{test}}$ without access to the presented image, and reconstruction generates an image $\hat{x}_I$ from the EEG. We denote a pair of an image and its EEG as $(x_I, x_E) \in \mathcal{D}$, where $x_I \in \mathbb{R}^{H \times W \times 3}$ is the stimulus with height $H$ and width $W$, and $x_E \in \mathbb{R}^{C \times T}$ is the EEG with $C$ channels and $T$ time points. Following prior work~\cite{song2024nice,wu2025ubp}, $\mathcal{D}$ is split into $\mathcal{D}_{\text{train}}$ and $\mathcal{D}_{\text{test}}$ whose concept sets $\mathcal{C}_{\text{train}}$ and $\mathcal{C}_{\text{test}}$ are disjoint, and all tasks are evaluated on the unseen concepts in $\mathcal{C}_{\text{test}}$.

\subsection{EEG Encoder}
\label{sec:eeg-encoder}

The two sides of EEG visual decoding start from very different conditions. Vision models are pretrained on large image collections and carry rich prior knowledge, whereas the EEG encoder is trained from scratch on limited and noisy recordings. Moreover, the recorded EEG is a fixed measurement, whereas the visual target of alignment is a design choice. We therefore keep the EEG side simple and focus on making full use of the visual side. We adopt the encoder of~\cite{liu2026blurfusion} as $f_E$, which consists of a spatial convolution across channels, a two-layer MLP along the temporal dimension, and a linear projection, and maps the EEG to $\mathbf{z} = f_E(x_E)$.

\subsection{Hierarchical Visual Features}
\label{sec:candidates}

The three levels of visual features correspond to the three mismatches between EEG and visual representations. For the fidelity mismatch, visual priors simulate different conditions of human visual perception, such as the decline of acuity away from the fovea~\cite{curcio1990human,rosenholtz2016capabilities}. For the granularity mismatch, layers span cues from perceptual to semantic~\cite{zeiler2014visualizing,yamins2014performance,guclu2015deep}. For the semantic mismatch, vision models with different architectures and pretraining organize semantics in different ways.

Given an image $x_I$, we apply $K$ visual priors $T_1, \dots, T_K$, encode each processed image with $N$ frozen vision models~\cite{dosovitskiy2021image} $M_1, \dots, M_N$, and extract features from $L$ layers $\ell_1, \dots, \ell_L$ of each model. The visual feature from prior $k$, layer $\ell$, and model $n$ is
\begin{equation}
  \mathbf{h}_{n,\ell,k} = M_n^{(\ell)}\big(T_k(x_I)\big),
  \label{eq:candidate}
\end{equation}
where $M_n^{(\ell)}$ denotes the feature extraction at layer $\ell$. The feature of an intermediate layer is the average of its patch tokens, and that of the final layer is the output embedding of the model. Since the vision models are frozen, all visual features are extracted once before training.

\subsection{Hierarchical Fusion}
\label{sec:fusion}

The heterogeneity of these features grows across the three levels. Features under different priors share one feature space, features from different layers of a model capture different levels of abstraction, and features from different vision models lie in different semantic spaces. They are therefore fused bottom-up in this order, so that each step addresses one of the three mismatches.

\noindent\textbf{Prior fusion.} Features under different visual priors are extracted from the same layer of the same vision model and thus lie in a shared feature space. These features are fused through learnable scalar weights, which adjust the contribution of each prior while preserving this space:
\begin{equation}
  \mathbf{u}_{n,\ell} = \sum_{k=1}^{K} \alpha_{n,\ell,k}\, \mathbf{h}_{n,\ell,k},
  \label{eq:prior}
\end{equation}
where $\boldsymbol{\alpha}_{n,\ell} = \operatorname{softmax}(\mathbf{a}_{n,\ell})$ and ${\mathbf{a}_{n,\ell} \in \mathbb{R}^{K}}$ are learnable logits.

\noindent\textbf{Layer fusion.} Features from different layers reflect distinct levels of abstraction and generally differ in dimensionality and scale, which makes a direct weighted sum unsuitable. Before fusion, each prior-fused feature is therefore projected by a layer-specific adapter $g_{n,\ell}$, a two-layer MLP, and $\ell_2$-normalized, unifying the layers in a common space. The adapter also provides additional flexibility to the frozen visual representations, allowing them to depart from the pretrained feature space toward one better suited to EEG alignment. The adapted features are then combined as
\begin{equation}
  \mathbf{v}_n = \operatorname{norm}\Big( \sum_{\ell=1}^{L} \beta_{n,\ell}\, \operatorname{norm}\big(g_{n,\ell}(\mathbf{u}_{n,\ell})\big) \Big),
  \label{eq:layer}
\end{equation}
where $\boldsymbol{\beta}_n = \operatorname{softmax}(\mathbf{b}_n)$ with learnable logits $\mathbf{b}_n \in \mathbb{R}^{L}$, and $\operatorname{norm}(\cdot)$ denotes $\ell_2$ normalization.

\noindent\textbf{Model fusion.} Vision models with different architectures and pretraining organize semantics in distinct ways~\cite{geirhos2019imagenet,kornblith2019similarity}, and fusing them in feature space risks blurring these differences. Each model is therefore kept as a separate branch, and the branches are fused at the score level, where the EEG--image similarity provides a common measure across models. A linear head per model maps $\mathbf{z}$ to $\mathbf{e}_n = \mathbf{W}_n \mathbf{z}$. The score of branch $n$ and the fused score are
\begin{equation}
  S_n = \mathbf{e}_n^{\top} \mathbf{v}_n,
  \qquad
  S = \sum_{n=1}^{N} \gamma_n S_n,
  \label{eq:score}
\end{equation}
where $\boldsymbol{\gamma} = \operatorname{softmax}(\mathbf{c})$ with learnable logits $\mathbf{c} \in \mathbb{R}^{N}$.

\subsection{Training Objective}
\label{sec:objective}

HiFuse is trained with a symmetric InfoNCE loss~\cite{oord2018cpc,radford2021clip}. For a batch of $B$ EEG--image pairs and a score function $s$, let $s_{ij}$ be the score between the $i$-th EEG and the $j$-th image. The loss is
\begin{equation}
  \begin{split}
    \mathcal{L}(s) = -\frac{1}{2B} \sum_{i=1}^{B} \Bigg[ & \log \frac{\exp(s_{ii}/\tau)}{\sum_{j=1}^{B} \exp(s_{ij}/\tau)} \\
    & + \log \frac{\exp(s_{ii}/\tau)}{\sum_{j=1}^{B} \exp(s_{ji}/\tau)} \Bigg],
  \end{split}
  \label{eq:infonce}
\end{equation}
where $\tau$ is the temperature. The main loss $\mathcal{L}_{\text{main}} = \mathcal{L}(S)$ supervises the fused score. The fused score alone does not constrain the individual branches, so every branch is also supervised with an auxiliary loss $\mathcal{L}_{\text{aux}} = \frac{1}{N} \sum_{n=1}^{N} \mathcal{L}(S_n)$, which requires each branch to align EEG and images on its own and the shared embedding $\mathbf{z}$ to serve every vision model. The total objective is
\begin{equation}
  \mathcal{L} = \mathcal{L}_{\text{main}} + \lambda\, \mathcal{L}_{\text{aux}},
  \label{eq:total}
\end{equation}
where $\lambda$ weights the auxiliary loss.

\subsection{Downstream Decoding}
\label{sec:downstream-method}

After training, HiFuse is frozen and applied to all three tasks (\cref{fig:framework}(b)).

\noindent\textbf{Retrieval.} Retrieval corresponds directly to the contrastive objective and requires no additional training. The test images are ranked by their fused score $S$ with the EEG.

\noindent\textbf{Classification.} Each test concept is represented by a prototype, and the EEG is assigned to the concept whose prototype scores highest. We consider two types of prototypes. Image prototypes~\cite{song2024nice} are built from other images of the test concepts that are not presented during EEG recording. Their embeddings $\mathbf{v}_n$ are averaged per concept, and the EEG is scored against them through \cref{eq:score}. Since these prototypes lie in the space already aligned with EEG, no additional training is required. Text prototypes encode the concept names with the CLIP text encoder~\cite{radford2021clip}, and a linear head, trained with a one-directional InfoNCE loss against the text prototypes of the training concepts, maps $\mathbf{z}$ to the text space. They require only the names of the concepts, extending decoding to concepts without reference images.

\begin{table*}[t]
  \centering
  \caption{Top-1 (T1) and top-5 (T5) accuracy of 200-way zero-shot retrieval on THINGS-EEG. NICE$^\dagger$ is reproduced because its original results follow the classification protocol (\cref{sec:downstream-method}).}
  \label{tab:eeg-retrieval}
  \footnotesize
  \renewcommand{\arraystretch}{1.15}
  \setlength{\tabcolsep}{2.6pt}
  \begin{tabular}{lcccccccccccccccccccccc}
    \toprule
    & \multicolumn{2}{c}{S1} & \multicolumn{2}{c}{S2} & \multicolumn{2}{c}{S3} & \multicolumn{2}{c}{S4} & \multicolumn{2}{c}{S5} & \multicolumn{2}{c}{S6} & \multicolumn{2}{c}{S7} & \multicolumn{2}{c}{S8} & \multicolumn{2}{c}{S9} & \multicolumn{2}{c}{S10} & \multicolumn{2}{c}{Avg} \\
    \cmidrule(lr){2-3}\cmidrule(lr){4-5}\cmidrule(lr){6-7}\cmidrule(lr){8-9}\cmidrule(lr){10-11}\cmidrule(lr){12-13}\cmidrule(lr){14-15}\cmidrule(lr){16-17}\cmidrule(lr){18-19}\cmidrule(lr){20-21}\cmidrule(lr){22-23}
    Method & T1 & T5 & T1 & T5 & T1 & T5 & T1 & T5 & T1 & T5 & T1 & T5 & T1 & T5 & T1 & T5 & T1 & T5 & T1 & T5 & T1 & T5 \\
    \midrule
    \multicolumn{23}{l}{\textit{Intra-subject: train and test on one subject}} \\
    NICE$^\dagger$ & 21.0 & 55.0 & 22.0 & 55.0 & 25.5 & 56.0 & 32.0 & 61.0 & 18.5 & 43.0 & 23.5 & 56.0 & 26.5 & 60.5 & 40.5 & 71.5 & 26.0 & 60.0 & 26.5 & 64.5 & 26.2 & 58.2 \\
    UBP & 41.2 & 70.5 & 51.2 & 80.9 & 51.2 & 82.0 & 51.1 & 76.9 & 42.2 & 72.8 & 57.5 & 83.5 & 49.0 & 79.9 & 58.6 & 85.8 & 45.1 & 76.2 & 61.5 & 88.2 & 50.9 & 79.7 \\
    NeuroBridge & 50.0 & 77.6 & 63.2 & 90.6 & 61.6 & 91.1 & 61.4 & 90.0 & 54.8 & 85.0 & 69.7 & 92.9 & 62.7 & 88.8 & 71.2 & 95.1 & 64.0 & 91.0 & 73.6 & 97.1 & 63.2 & 89.9 \\
    BrainHIVE & 64.3 & 88.8 & 76.3 & 95.3 & 74.0 & 95.0 & 67.0 & 91.8 & 68.0 & 91.5 & 81.5 & 96.3 & 76.8 & 96.8 & 84.8 & 98.5 & 76.8 & 95.8 & 87.3 & 99.3 & 75.7 & 94.6 \\
    ShallowAlign & 75.0 & 94.3 & 87.5 & 98.9 & 83.2 & 98.2 & 79.5 & 96.1 & 74.6 & 96.4 & 89.9 & 99.3 & 78.5 & 97.3 & 86.9 & 99.4 & 81.3 & 97.8 & 89.3 & 99.1 & 82.6 & 97.7 \\
    SAMGA & 85.2 & 95.5 & 94.4 & 99.8 & 91.8 & 98.2 & 89.7 & 98.7 & 86.3 & 98.4 & 97.2 & 99.9 & 89.2 & 98.7 & 94.8 & 99.8 & 88.7 & 99.2 & 96.4 & 99.8 & 91.3 & 98.8 \\
    \rowcolor{gray!12}
    HiFuse & \textbf{97.7} & \textbf{100.0} & \textbf{97.0} & \textbf{99.9} & \textbf{97.8} & \textbf{100.0} & \textbf{98.3} & \textbf{99.8} & \textbf{94.3} & \textbf{99.2} & \textbf{98.5} & \textbf{100.0} & \textbf{97.8} & \textbf{99.8} & \textbf{97.7} & \textbf{100.0} & \textbf{96.3} & \textbf{100.0} & \textbf{97.5} & \textbf{100.0} & \textbf{97.3} & \textbf{99.9} \\
    \midrule
    \multicolumn{23}{l}{\textit{Inter-subject: leave-one-subject-out}} \\
    NICE$^\dagger$ & 11.0 & 28.0 & 13.5 & 30.5 & 10.0 & 30.0 & 10.0 & 31.0 & 7.0 & 22.5 & 8.0 & 31.5 & 8.5 & 22.0 & 10.0 & 31.0 & 12.0 & 32.0 & 14.5 & 40.5 & 10.4 & 29.9 \\
    UBP & 11.5 & 29.7 & 15.5 & 40.0 & 9.8 & 27.0 & 13.0 & 32.3 & 8.8 & 33.8 & 11.7 & 31.0 & 10.2 & 23.8 & 12.2 & 32.2 & 15.5 & 40.5 & 16.0 & 43.5 & 12.4 & 33.4 \\
    NeuroBridge & 23.2 & 52.4 & 21.2 & 49.3 & 13.2 & 36.5 & 17.0 & 45.3 & 14.5 & 37.7 & 25.0 & 55.0 & 15.3 & 45.1 & 20.1 & 44.9 & 13.7 & 36.5 & 27.2 & 56.3 & 19.0 & 45.9 \\
    ShallowAlign & 23.5 & 53.2 & 30.6 & 60.4 & 10.0 & 28.1 & 19.5 & 48.3 & 18.1 & 45.2 & 22.7 & 49.8 & 18.6 & 46.0 & 17.3 & 46.1 & 23.0 & 54.8 & 34.4 & 62.0 & 21.8 & 49.4 \\
    SAMGA & 36.3 & 69.8 & 42.2 & 71.7 & 24.7 & 50.7 & 34.0 & 66.7 & 30.0 & 64.3 & \textbf{35.2} & \textbf{67.7} & 35.1 & 61.0 & 28.7 & 59.5 & 28.1 & 57.0 & 49.6 & 79.4 & 34.4 & 64.8 \\
    \rowcolor{gray!12}
    HiFuse & \textbf{51.0} & \textbf{81.0} & \textbf{51.3} & \textbf{81.8} & \textbf{28.7} & \textbf{53.8} & \textbf{35.9} & \textbf{70.2} & \textbf{33.1} & \textbf{66.0} & 30.0 & 63.3 & \textbf{40.1} & \textbf{70.2} & \textbf{33.1} & \textbf{64.3} & \textbf{33.5} & \textbf{64.4} & \textbf{57.8} & \textbf{87.0} & \textbf{39.5} & \textbf{70.2} \\
    \bottomrule
  \end{tabular}
\end{table*}

\begin{table}[t]
  \centering
  \caption{Top-1 (T1) and top-5 (T5) accuracy of 200-way zero-shot retrieval on THINGS-MEG.}
  \label{tab:meg-retrieval}
  \footnotesize
  \renewcommand{\arraystretch}{1.15}
  \setlength{\tabcolsep}{2.2pt}
  \begin{tabular}{lcccccccccc}
    \toprule
    & \multicolumn{2}{c}{S1} & \multicolumn{2}{c}{S2} & \multicolumn{2}{c}{S3} & \multicolumn{2}{c}{S4} & \multicolumn{2}{c}{Avg} \\
    \cmidrule(lr){2-3}\cmidrule(lr){4-5}\cmidrule(lr){6-7}\cmidrule(lr){8-9}\cmidrule(lr){10-11}
    Method & T1 & T5 & T1 & T5 & T1 & T5 & T1 & T5 & T1 & T5 \\
    \midrule
    \multicolumn{11}{l}{\textit{Intra-subject: train and test on one subject}} \\
    NICE & 9.6 & 27.8 & 18.5 & 47.8 & 14.2 & 41.6 & 9.0 & 26.6 & 12.8 & 36.0 \\
    UBP & 15.0 & 38.0 & 46.0 & 80.5 & 27.3 & 59.0 & 18.5 & 43.5 & 26.7 & 55.2 \\
    NeuroBridge & 16.5 & 41.6 & 53.7 & 85.3 & 40.4 & 73.2 & 18.1 & 43.1 & 32.2 & 60.8 \\
    BrainHIVE & 14.0 & 31.8 & 63.8 & 91.8 & 41.0 & 78.3 & 17.0 & 41.0 & 33.9 & 60.7 \\
    ShallowAlign & 25.5 & 54.5 & 81.9 & 97.4 & 56.0 & 87.5 & 28.6 & 58.3 & 48.0 & 74.4 \\
    SAMGA & 26.3 & 53.6 & 77.5 & 94.9 & 61.3 & 86.2 & 27.1 & 55.1 & 48.1 & 72.5 \\
    \rowcolor{gray!12}
    HiFuse & \textbf{38.6} & \textbf{69.2} & \textbf{96.2} & \textbf{100.0} & \textbf{80.8} & \textbf{98.1} & \textbf{46.6} & \textbf{75.5} & \textbf{65.6} & \textbf{85.7} \\
    \midrule
    \multicolumn{11}{l}{\textit{Inter-subject: leave-one-subject-out}} \\
    UBP & 2.0 & 5.7 & 1.5 & 17.2 & 2.7 & 10.5 & 2.5 & 8.0 & 2.2 & 10.4 \\
    NeuroBridge & 4.3 & 13.1 & 3.6 & 15.6 & 3.0 & 11.2 & 2.5 & 11.3 & 3.4 & 12.8 \\
    ShallowAlign & 1.3 & 6.9 & 6.6 & 18.5 & 5.4 & 18.5 & 1.5 & 7.9 & 3.7 & 13.0 \\
    SAMGA & \textbf{5.6} & \textbf{13.5} & \textbf{9.0} & 23.7 & 6.3 & 21.5 & 3.7 & 7.6 & \textbf{6.1} & 16.6 \\
    \rowcolor{gray!12}
    HiFuse & 2.1 & 8.7 & 8.0 & \textbf{25.8} & \textbf{10.1} & \textbf{28.1} & \textbf{3.8} & \textbf{13.5} & 6.0 & \textbf{19.0} \\
    \bottomrule
  \end{tabular}
\end{table}
 
\noindent\textbf{Reconstruction.} The pretrained image generator~\cite{rombach2022high,podell2023sdxl} is conditioned on CLIP image embeddings rather than on the alignment space of HiFuse, so a linear head maps $\mathbf{z}$ to the CLIP ViT-H/14~\cite{cherti2023reproducible} embedding of the stimulus. The head is trained with a mean squared error loss, which matches the embedding expected by the generator, and a symmetric InfoNCE loss, which keeps the predictions discriminative across images. The predicted embedding conditions SDXL-Turbo~\cite{sauer2024sdxlturbo} through IP-Adapter~\cite{ye2023ipadapter} to generate the image $\hat{x}_I$.
\section{Experiments}
\label{sec:experiments}

\subsection{Setup}
\label{sec:setup}

\noindent\textbf{Datasets.} We conduct our experiments on THINGS-EEG~\cite{gifford2022things} and THINGS-MEG~\cite{hebart2023things}. THINGS-EEG contains 63-channel recordings from 10 subjects using the rapid serial visual presentation (RSVP) paradigm, with 1,654 concepts $\times$ 10 images $\times$ 4 repetitions in the training set and 200 concepts $\times$ 1 image $\times$ 80 repetitions in the test set. THINGS-MEG contains 271-channel recordings from 4 subjects, with 1,654 concepts $\times$ 12 images $\times$ 1 repetition in the training set and 200 concepts $\times$ 1 image $\times$ 12 repetitions in the test set. Following the standard preprocessing pipeline of previous work~\cite{song2024nice}, the recordings are epoched from 0 to 1,000\,ms after stimulus onset and downsampled to 250\,Hz for EEG and 200\,Hz for MEG. EEG is whitened by multivariate noise normalization, and MEG is z-scored per channel. Repetitions are averaged, resulting in 16,540 training samples for EEG, 19,848 for MEG, and 200 test samples per subject.

\noindent\textbf{Implementation details.} We use $K=3$ visual priors, namely the original image, Gaussian blur, and foveated blur~\cite{wu2025ubp}, and $N=2$ vision models, namely InternViT-6B~\cite{chen2024internvl,chen2024internvl25} and EVA-02-E~\cite{sun2023evaclip}. Each model contributes $L=2$ layers, the final layer and an intermediate layer chosen with reference to the layer-wise analysis of ShallowAlign~\cite{du2026shallowalign} (layer 26 for InternViT-6B and layer 35 for EVA-02-E), giving 12 visual features per image. HiFuse is trained on two NVIDIA GeForce RTX 3090 GPUs with the AdamW optimizer~\cite{loshchilov2019adamw} and a batch size of 1,024, and $\lambda$ is set to 0.5. Since inter-subject training uses about nine times as many samples and must generalize to unseen subjects, the two settings use separate hyperparameters. For intra-subject decoding, we train for 150 epochs with a learning rate of 1e-3, a weight decay of 1e-2, and $\tau = 1.0$. For inter-subject decoding, we train for 100 epochs with a learning rate of 1e-4, a weight decay of 1e-3, and $\tau = 0.05$. All results use the last checkpoint and are reported as the mean $\pm$ std over five seeds. More details are in the supplement.

\subsection{Decoding Performance}
\label{sec:performance}

\noindent\textbf{Retrieval.} We evaluate 200-way zero-shot retrieval with top-1 and top-5 accuracy. \cref{tab:eeg-retrieval} compares HiFuse on THINGS-EEG with NICE~\cite{song2024nice}, UBP~\cite{wu2025ubp}, NeuroBridge~\cite{zhang2026neurobridge}, BrainHIVE~\cite{zheng2026brainhive}, ShallowAlign~\cite{du2026shallowalign}, and SAMGA~\cite{jiang2026samga}. HiFuse achieves the best results in both settings, with a top-1 accuracy of 97.3\% and a top-5 accuracy of 99.9\% in intra-subject decoding, and 39.5\% and 70.2\% in inter-subject decoding. Compared with SAMGA, the strongest of prior works, HiFuse improves top-1 accuracy by 6.0 and 5.1 percentage points, respectively. On THINGS-MEG (\cref{tab:meg-retrieval}), HiFuse likewise achieves the highest intra-subject accuracy, with a top-1 accuracy of 65.6\% and a top-5 accuracy of 85.7\%, and remains competitive in inter-subject decoding, with the highest top-5 accuracy of 19.0\%.

\begin{table}[t]
  \centering
  \caption{Top-1 and top-5 accuracy of 200-way zero-shot classification on THINGS-EEG (intra-subject).}
  \label{tab:classification}
  \footnotesize
  \renewcommand{\arraystretch}{1.12}
  \begin{tabular}{llcc}
    \toprule
    Prototype & Method & Top-1 & Top-5 \\
    \midrule
    \multirow{2}{*}{Image} & NICE & 13.8 & 39.5 \\
    & \cellcolor{gray!12}HiFuse & \cellcolor{gray!12}\textbf{\res{31.5}{0.2}} & \cellcolor{gray!12}\textbf{\res{60.5}{0.2}} \\
    \midrule
    \multirow{3}{*}{Text} & ATM & 7.4 & 20.6 \\
    & UMind & 12.0 & 34.4 \\
    & \cellcolor{gray!12}HiFuse & \cellcolor{gray!12}\textbf{\res{13.6}{0.5}} & \cellcolor{gray!12}\textbf{\res{41.1}{1.0}} \\
    \bottomrule
  \end{tabular}
\end{table}

\begin{table}[t]
  \centering
  \caption{Reconstruction quality on THINGS-EEG (intra-subject).}
  \label{tab:reconstruction}
  \footnotesize
  \renewcommand{\arraystretch}{1.12}
  \setlength{\tabcolsep}{1.3pt}
  \begin{tabular}{lccccccc}
    \toprule
    & \multicolumn{4}{c}{Low-level} & \multicolumn{3}{c}{High-level} \\
    \cmidrule(lr){2-5}\cmidrule(lr){6-8}
    Method & PixCorr$\uparrow$ & SSIM$\uparrow$ & Alex(2)$\uparrow$ & Alex(5)$\uparrow$ & Incep$\uparrow$ & CLIP$\uparrow$ & SwAV$\downarrow$ \\
    \midrule
    CogCap & 0.150 & 0.347 & 0.754 & 0.623 & 0.669 & 0.715 & 0.590 \\
    BrainHIVE & 0.195 & 0.336 & 0.843 & 0.905 & 0.756 & 0.808 & 0.554 \\
    AVDE & 0.147 & 0.366 & 0.766 & 0.835 & 0.724 & 0.747 & 0.586 \\
    \rowcolor{gray!12}
    HiFuse & \textbf{0.197} & \textbf{0.435} & \textbf{0.850} & \textbf{0.906} & \textbf{0.785} & \textbf{0.821} & \textbf{0.544} \\
    \midrule
    \textit{GT-Embed.} & 0.269 & 0.461 & 0.940 & 0.992 & 0.997 & 1.000 & 0.261 \\
    \bottomrule
  \end{tabular}
\end{table}
 
\noindent\textbf{Classification.} We evaluate 200-way zero-shot classification in the intra-subject setting. As shown in \cref{tab:classification}, HiFuse achieves the highest accuracy with both types of prototypes. With image prototypes, it reaches a top-1 accuracy of 31.5\% and a top-5 accuracy of 60.5\%, compared with 13.8\% and 39.5\% for NICE~\cite{song2024nice}. With text prototypes, it reaches 13.6\% and 41.1\%, compared with 12.0\% and 34.4\% for UMind~\cite{xu2027umind} and 7.4\% and 20.6\% for ATM~\cite{li2024atm}.

\noindent\textbf{Reconstruction.} We evaluate the reconstructed images with seven metrics, where PixCorr, SSIM~\cite{wang2004image}, AlexNet(2), and AlexNet(5)~\cite{krizhevsky2017imagenet} measure low-level similarity, and Inception~\cite{szegedy2016rethinking}, CLIP~\cite{radford2021clip}, and SwAV~\cite{caron2020unsupervised} measure high-level similarity. As shown in \cref{tab:reconstruction}, HiFuse achieves the best results on all seven metrics compared with CognitionCapturer~\cite{zhang2025cognitioncapturer}, BrainHIVE~\cite{zheng2026brainhive}, and AVDE~\cite{dai2026avde}, with a PixCorr of 0.197, an SSIM of 0.435, and a CLIP score of 0.821. GT-Embedding gives the upper bound of the generation pipeline.

\begin{figure*}[t]
  \centering
  \includegraphics[width=\linewidth]{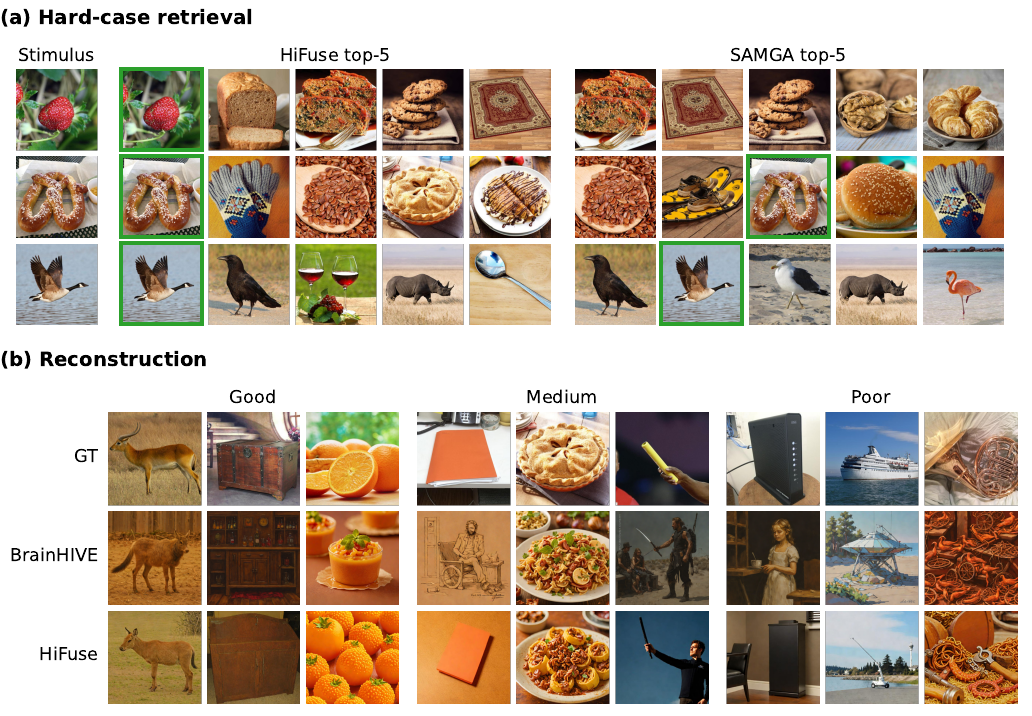}
  \caption{Qualitative comparison on subject 8 (intra-subject). (a) Each row shows the presented stimulus followed by the 200-way top-5 of HiFuse and SAMGA. (b) Each column shows the ground truth of a stimulus and its reconstructions by BrainHIVE and HiFuse.}
  \label{fig:qualitative}
\end{figure*}

\noindent\textbf{Qualitative results.} \cref{fig:qualitative} presents results on subject 8. Since the original papers do not provide results on all test stimuli, we reproduce SAMGA and BrainHIVE with their official code. In the hard-case retrieval of \cref{fig:qualitative}a, HiFuse distinguishes between similar objects of the same broad category, such as different birds or foods, while SAMGA ranks another bird or food first in these examples. \cref{fig:qualitative}b compares reconstructions of HiFuse and BrainHIVE on the same stimuli, grouped into good, medium, and poor cases by terciles of the CLIP score. In the good cases, HiFuse preserves the object and its overall appearance. In the medium cases, it keeps part of the semantics or details, such as the shape of the object, and even in the poor cases it retains some information about the stimulus, such as its global color and layout. Overall, HiFuse produces better reconstructions than BrainHIVE.

\subsection{Ablation Study}
\label{sec:ablation}

\begin{table}[t]
  \captionsetup{type=figure}
  \centering
  \includegraphics[width=\linewidth]{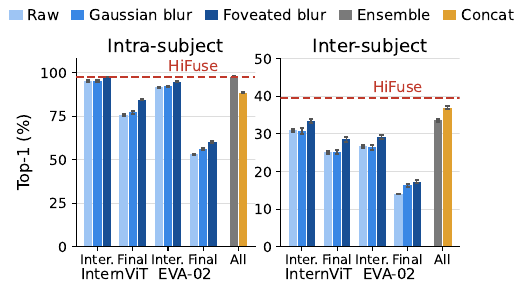}
  \caption{Top-1 accuracy of single sources and their direct combinations. Error bars show the standard deviation over five seeds.}
  \label{fig:single-sweep}
\end{table}

\begin{figure}[t]
  \captionsetup{type=table}
  \centering
  \caption{Top-1 accuracy of HiFuse and its ablation variants.}
  \label{tab:ablation}
  \small
  \renewcommand{\arraystretch}{1.12}
  \setlength{\tabcolsep}{4.5pt}
  \begin{tabular}{llcc}
    \toprule
    & Variant & Intra-subject & Inter-subject \\
    \midrule
    \rowcolor{gray!12}
    \multicolumn{2}{l}{HiFuse (full)} & \textbf{\res{97.3}{0.2}} & \textbf{\res{39.5}{0.5}} \\
    \midrule
    \multirow{3}{*}{Hierarchy} & w/o prior fusion & \res{96.2}{0.1} & \res{37.7}{0.4} \\
    & w/o layer fusion & \res{90.5}{0.7} & \res{31.8}{0.2} \\
    & w/o model fusion & \res{94.9}{0.0} & \res{35.6}{0.4} \\
    \midrule
    \multirow{3}{*}{Fusion} & Feature-level & \res{94.0}{0.3} & \res{38.0}{0.2} \\
    & w/o auxiliary loss & \res{96.0}{0.3} & \res{38.4}{0.7} \\
    & Mean at all levels & \res{97.0}{0.3} & \res{37.9}{0.4} \\
    \bottomrule
  \end{tabular}
\end{figure}
 
\noindent\textbf{Visual sources.} \cref{fig:single-sweep} compares HiFuse with twelve single-source baselines, each of which aligns EEG to one visual feature, and with two direct combinations of these features. Among the single sources, intermediate layers, foveated blur, and InternViT are the strongest in both settings, in line with ShallowAlign~\cite{du2026shallowalign} and UBP~\cite{wu2025ubp}. Yet even the source that combines all three falls 6.1 percentage points short of HiFuse in the inter-subject setting, showing that the best fixed assumption about what EEG reflects cannot match a visual target shaped through alignment with EEG. Combining the sources directly does not close this gap. Concat aligns EEG to the concatenation of the twelve features, Ensemble averages the scores of the twelve single-source models, and HiFuse is above both across subjects. Intra-subject accuracy approaches saturation, which leaves little room to separate the strongest methods, and HiFuse stays close to Ensemble with a single model, whereas Ensemble must train and run twelve encoders at a much higher cost.

\noindent\textbf{Component ablation.} \cref{tab:ablation} reports the ablation of HiFuse. To measure the contribution of each level, we keep a single prior, layer, or model and average over all choices at that level. All three levels contribute in both settings, with layer fusion contributing the most, as removing it lowers the accuracy to 90.5\% and 31.8\%, followed by model fusion (94.9\% and 35.6\%) and prior fusion (96.2\% and 37.7\%). We further validate the effectiveness of the fusion design. Score-level fusion of the two vision models outperforms feature-level fusion, which reaches 94.0\% and 38.0\%. The auxiliary loss improves both settings, as removing it lowers the accuracy to 96.0\% and 38.4\%. The learned weights are more effective across subjects, where replacing them with a mean costs 1.6 points.

\subsection{Fusion Contribution}
\label{sec:fusion-contribution}

\begin{figure}[t]
  \centering
  \includegraphics[width=0.94\linewidth]{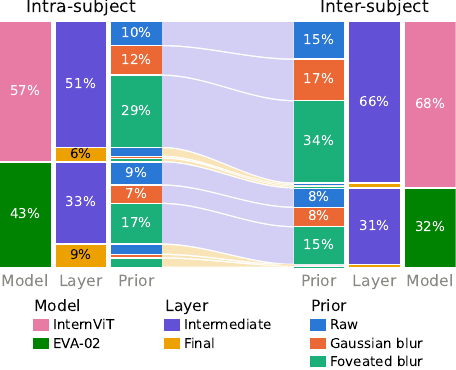}
  \caption{Contribution of each visual feature to the HiFuse score in intra-subject and inter-subject retrieval.}
  \label{fig:fusion-contribution}
\end{figure}

To understand how HiFuse uses the different visual sources, we measure the contribution of each source to the decision in \cref{fig:fusion-contribution}, since the learned weights do not fully reflect its importance. The contribution of a source is its share of the score variance across test images, as detailed in the supplement. Intermediate layers account for most of the contribution in both settings. In the inter-subject setting, they account for almost all of it, and contributions concentrate more on the InternViT intermediate layer. One possible explanation is that the EEG information transferable across subjects resides mainly in intermediate representations. Without being told which source to prefer, HiFuse favors intermediate layers and foveated blur, the choices that UBP~\cite{wu2025ubp} and ShallowAlign~\cite{du2026shallowalign} made empirically, while the complementary information of the other sources carries its inter-subject performance beyond these choices alone.

\subsection{Decoding Capability}
\label{sec:capability}

\begin{figure}[t]
  \centering
  \includegraphics[width=\linewidth]{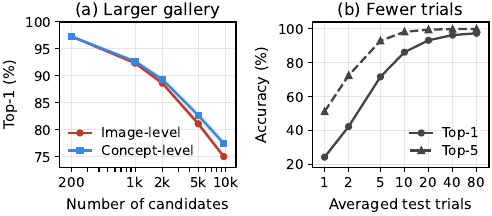}
  \caption{Intra-subject retrieval with (a) larger galleries and (b) fewer averaged test repetitions. Shaded bands show the standard deviation over five seeds.}
  \label{fig:beyond-saturation}
\end{figure}

Since intra-subject 200-way retrieval approaches saturation, we further evaluate HiFuse in two more demanding settings. HiFuse scales well to larger galleries. \cref{fig:beyond-saturation}a enlarges the gallery with unseen THINGS~\cite{hebart2019things} images, averaging over five random sets of distractors. Image-level retrieval counts only the presented image as correct, and concept-level retrieval counts any image of the target concept. With 9,567 candidates, about 48 times the standard gallery, HiFuse still reaches an image-level top-1 accuracy of 75.1\%. The gap to concept-level retrieval is only 2.4 percentage points, indicating that HiFuse rarely confuses the presented image with other images of the same concept, even at this scale.

HiFuse also remains effective on much noisier inputs. \cref{fig:beyond-saturation}b averages 1 to 80 test repetitions drawn without replacement, over ten random draws. From a single trial, HiFuse reaches a top-1 accuracy of 24.2\%, about 48 times the chance level. Five trials already give a top-1 accuracy of 71.6\%, and ten trials, one eighth of the full 80 repetitions, give a top-5 accuracy of 98.1\%.

\subsection{Spatiotemporal Interpretability}
\label{sec:region-time}

\begin{figure}[t]
  \centering
  \includegraphics[width=\linewidth]{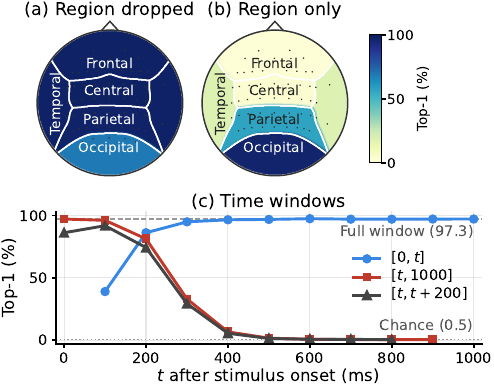}
  \caption{Intra-subject top-1 accuracy with (a) one brain region dropped, (b) only one region kept, and (c) restricted time windows.}
  \label{fig:region-time}
\end{figure}

To assess whether the decoding of HiFuse rests on neurally plausible signals, we retrain it on restricted channels and time windows. \cref{fig:region-time}a and b show that decoding is dominated by the occipital region, which alone reaches a top-1 accuracy of 95.4\% and whose removal causes by far the largest decrease, consistent with the central role of the occipital cortex in visual processing~\cite{grill2004human}. \cref{fig:region-time}c shows that decoding accuracy peaks in the 100--300\,ms window after stimulus onset, which alone reaches 91.9\%, suggesting that decoding relies mainly on the early visual response to the stimulus~\cite{cichy2014resolving}. Later windows should be interpreted with caution, as they also contain responses to subsequent images.
\section{Conclusion}
\label{sec:conclusion}

We present HiFuse, a hierarchical visual fusion framework for unified EEG visual decoding. To address the fidelity, granularity, and semantic mismatches, HiFuse integrates visual priors, layers, and vision models level by level, with the fusion adapting to their growing heterogeneity. The visual target thus takes shape through alignment with EEG, and HiFuse achieves state-of-the-art performance in retrieval, classification, and reconstruction.

\noindent\textbf{Limitations and future work.} Decoding remains challenging for unseen subjects, much larger galleries, and single-trial EEG. In addition, although free of fixed assumptions about EEG, HiFuse still draws on a predefined pool of visual sources. A promising direction is to derive the visual target directly from neural signals.
 
{
    \small

}

\clearpage
\ifnum\value{page}>1\renewcommand{\thepage}{S\arabic{page}}\fi
\setcounter{page}{1}
\setcounter{section}{0}
\setcounter{figure}{0}
\setcounter{table}{0}
\setcounter{equation}{0}
\renewcommand{\thesection}{\Alph{section}}
\renewcommand{\thefigure}{S\arabic{figure}}
\renewcommand{\thetable}{S\arabic{table}}
\renewcommand{\theequation}{S\arabic{equation}}
\renewcommand{\theHsection}{S.\Alph{section}}
\renewcommand{\theHfigure}{S\arabic{figure}}
\renewcommand{\theHtable}{S\arabic{table}}
\renewcommand{\theHequation}{S\arabic{equation}}
\maketitlesupplementary

\begingroup
\setlength{\dblfloatsep}{8pt plus 2pt minus 2pt}
\setlength{\floatsep}{8pt plus 2pt minus 2pt}
\setlength{\dbltextfloatsep}{10pt plus 2pt minus 2pt}
\setlength{\textfloatsep}{10pt plus 2pt minus 2pt}
\setlength{\intextsep}{8pt plus 2pt minus 2pt}
\renewcommand{\topfraction}{0.95}
\renewcommand{\bottomfraction}{0.95}
\renewcommand{\dbltopfraction}{0.85}
\renewcommand{\textfraction}{0.03}
\renewcommand{\floatpagefraction}{0.88}
\renewcommand{\dblfloatpagefraction}{0.88}
\setcounter{topnumber}{4}
\setcounter{bottomnumber}{4}
\setcounter{totalnumber}{6}
\setcounter{dbltopnumber}{3}

\newenvironment{supplementpair}{%
  \begin{figure*}[!t]\begingroup
  \renewenvironment{figure*}[1][]{\par\captionsetup{type=figure}}{\par\medskip}%
  \renewenvironment{table*}[1][]{\par\captionsetup{type=table}}{\par}%
}{\endgroup\end{figure*}}

\section{Implementation Details}
\label{sec:suppl-implementation}

\noindent\textbf{Visual features and priors.} We use InternViT-6B-448px-V2\_5 and EVA02-E-14-plus as the frozen vision models. Intermediate features are obtained by averaging the patch tokens of layer 26 and layer 35, respectively, and final features use the output embedding of each model. Features are extracted under three visual priors without $\ell_2$ normalization prior to fusion. Gaussian blur uses a $15\times15$ kernel, and foveated blur~\cite{wu2025ubp} blends the original image with a version blurred by a $51\times51$ Gaussian kernel using an original-image weight of $0.5e^{-3r}$, where $r\in[0,1]$ is the normalized distance from the image center to the boundary.

\noindent\textbf{Network architecture.} The EEG encoder $f_E$ applies a spatial convolution with 25 filters and non-negative weights followed by batch normalization, then a two-layer MLP with 200 units per layer, ELU activations, and dropout rates of 0.25 and 0.65 along the temporal dimension (shared across filters). The outputs are flattened and linearly projected to the 1,024-dimensional embedding $\mathbf{z}$. Each layer adapter $g_{n,\ell}$ is a separate two-layer MLP mapping input dimension $d$ to hidden dimension $d/4$ and output dimension $d/2$, with an ELU activation and dropout of 0.75 in between. Adapted features are $\ell_2$-normalized before layer fusion, and the fused visual embedding is normalized again before scoring. For inter-subject decoding, layer fusion uses layer attention: a shared scorer per vision-model branch applies LayerNorm, a 256-unit linear layer, GELU, and a one-unit linear layer to each normalized layer feature, adding its output to $b_{n,\ell}$ before the softmax in \cref{eq:layer} of the main paper.

\noindent\textbf{Downstream decoding.} For image-prototype classification, each concept prototype averages the branch embeddings of 11--25 unseen reference images and is $\ell_2$-normalized per branch. Text prototypes are encoded with the frozen CLIP ViT-H/14 text encoder using the prompt ``a photo of a \{class\}''; a linear head maps $\mathbf{z}$ to the text space and is trained with one-directional InfoNCE ($\tau=0.07$) over the 1,654 training concepts. The reconstruction head linearly maps $\mathbf{z}$ to the 1,024-dimensional CLIP ViT-H/14 image embedding, minimizing mean squared error on unnormalized features plus $0.5\times$ symmetric InfoNCE ($\tau=0.07$) on normalized features. Both heads are trained for 100 epochs with AdamW (learning rate $10^{-3}$, weight decay $10^{-2}$, batch size 1,024). Reconstruction preserves the predicted feature norm when conditioning the generator, and metrics are averaged over ten generated samples per test stimulus.

\begin{table}[!t]
  \centering
  \caption{Per-subject 200-way retrieval accuracy (\%) of HiFuse on THINGS-EEG across five seeds.}
  \label{tab:suppl-eeg-retrieval-stats}
  \small
  \renewcommand{\arraystretch}{1.12}
  \setlength{\tabcolsep}{3.5pt}
  \begin{tabular}{lcccc}
    \toprule
    & \multicolumn{2}{c}{Intra-subject} & \multicolumn{2}{c}{Inter-subject} \\
    \cmidrule(lr){2-3}\cmidrule(lr){4-5}
    Subject & Top-1 & Top-5 & Top-1 & Top-5 \\
    \midrule
    S1 & \res{97.7}{0.8} & \res{100.0}{0.0} & \res{51.0}{2.1} & \res{81.0}{1.6} \\
    S2 & \res{97.0}{0.7} & \res{99.9}{0.2} & \res{51.3}{3.3} & \res{81.8}{1.9} \\
    S3 & \res{97.8}{1.4} & \res{100.0}{0.0} & \res{28.7}{1.5} & \res{53.8}{1.8} \\
    S4 & \res{98.3}{0.3} & \res{99.8}{0.3} & \res{35.9}{1.9} & \res{70.2}{1.7} \\
    S5 & \res{94.3}{0.6} & \res{99.2}{0.4} & \res{33.1}{1.4} & \res{66.0}{2.0} \\
    S6 & \res{98.5}{0.7} & \res{100.0}{0.0} & \res{30.0}{2.1} & \res{63.3}{2.2} \\
    S7 & \res{97.8}{0.3} & \res{99.8}{0.3} & \res{40.1}{2.2} & \res{70.2}{2.3} \\
    S8 & \res{97.7}{0.8} & \res{100.0}{0.0} & \res{33.1}{1.4} & \res{64.3}{1.6} \\
    S9 & \res{96.3}{0.8} & \res{100.0}{0.0} & \res{33.5}{2.0} & \res{64.4}{1.4} \\
    S10 & \res{97.5}{0.6} & \res{100.0}{0.0} & \res{57.8}{0.9} & \res{87.0}{1.3} \\
    \midrule
    Avg & \res{97.3}{0.2} & \res{99.9}{0.0} & \res{39.5}{0.5} & \res{70.2}{0.4} \\
    \bottomrule
  \end{tabular}
\end{table}
\begin{table}[!t]
  \centering
  \caption{Per-subject 200-way retrieval accuracy (\%) of HiFuse on THINGS-MEG across five seeds.}
  \label{tab:suppl-meg-retrieval-stats}
  \small
  \renewcommand{\arraystretch}{1.12}
  \setlength{\tabcolsep}{3.5pt}
  \begin{tabular}{lcccc}
    \toprule
    & \multicolumn{2}{c}{Intra-subject} & \multicolumn{2}{c}{Inter-subject} \\
    \cmidrule(lr){2-3}\cmidrule(lr){4-5}
    Subject & Top-1 & Top-5 & Top-1 & Top-5 \\
    \midrule
    S1 & \res{38.6}{2.2} & \res{69.2}{2.9} & \res{2.1}{0.4} & \res{8.7}{0.6} \\
    S2 & \res{96.2}{0.7} & \res{100.0}{0.0} & \res{8.0}{0.5} & \res{25.8}{1.3} \\
    S3 & \res{80.8}{1.7} & \res{98.1}{0.8} & \res{10.1}{1.9} & \res{28.1}{0.4} \\
    S4 & \res{46.6}{1.8} & \res{75.5}{2.3} & \res{3.8}{0.4} & \res{13.5}{1.8} \\
    \midrule
    Avg & \res{65.6}{0.5} & \res{85.7}{0.8} & \res{6.0}{0.5} & \res{19.0}{0.5} \\
    \bottomrule
  \end{tabular}
\end{table}
 
\noindent\textbf{Evaluation protocol.} Unless noted otherwise, all supplementary experiments follow the main-paper setup on THINGS-EEG, evaluate the last checkpoint, and report top-1 and top-5 accuracy (\%) as mean $\pm$ sample standard deviation over five seeds (shown as error bars in plots), first averaging across subjects within each seed.

\begin{supplementpair}
\begin{figure*}
  \centering
  \includegraphics[width=0.85\linewidth]{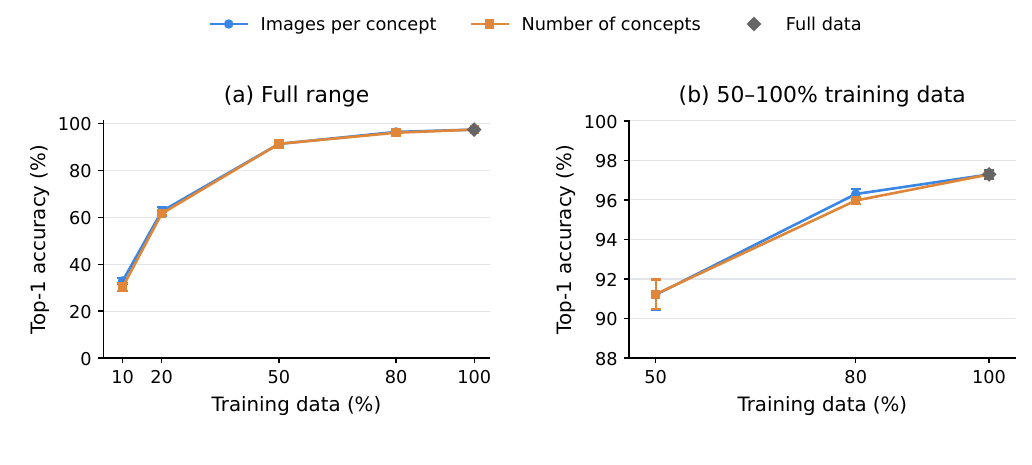}
  \caption{Intra-subject top-1 retrieval of HiFuse on THINGS-EEG under reduced training data, varying either images per concept or the number of concepts at matched sample counts. Panel (b) enlarges the 50--100\% range.}
  \label{fig:suppl-training-data}
\end{figure*}

\begin{table*}[t]
  \centering
  \caption{Intra-subject retrieval on THINGS-EEG under reduced training data, varying either images per concept or the number of concepts at matched sample counts (2,400 optimization steps).}
  \label{tab:suppl-training-data}
  \small
  \renewcommand{\arraystretch}{1.15}
  \setlength{\tabcolsep}{4pt}
  \begin{tabular}{lrrrrrccc}
    \toprule
    Reduced factor & Fraction & Concepts & Images/concept & Samples & Epochs & Top-1 & Top-5 & MRR \\
    \midrule
    \multirow{4}{*}{Images per concept} & 10\% & 1,654 & 1 & 1,654 & 2400 & \res{32.9}{1.2} & \res{64.0}{1.0} & \res{0.473}{0.008} \\
     & 20\% & 1,654 & 2 & 3,308 & 800 & \res{62.5}{1.9} & \res{89.6}{0.9} & \res{0.743}{0.012} \\
     & 50\% & 1,654 & 5 & 8,270 & 300 & \res{91.2}{0.8} & \res{99.2}{0.1} & \res{0.948}{0.004} \\
     & 80\% & 1,654 & 8 & 13,232 & 200 & \res{96.3}{0.3} & \res{99.7}{0.0} & \res{0.979}{0.001} \\
    \midrule
    \multirow{4}{*}{Number of concepts} & 10\% & 165 & 10 & 1,650 & 2400 & \res{30.3}{1.5} & \res{61.3}{1.6} & \res{0.446}{0.015} \\
     & 20\% & 331 & 10 & 3,310 & 800 & \res{61.5}{0.7} & \res{88.5}{0.4} & \res{0.733}{0.006} \\
     & 50\% & 827 & 10 & 8,270 & 300 & \res{91.2}{0.7} & \res{99.1}{0.1} & \res{0.948}{0.005} \\
     & 80\% & 1,323 & 10 & 13,230 & 200 & \res{96.0}{0.2} & \res{99.8}{0.1} & \res{0.977}{0.001} \\
    \midrule
    Full data & 100\% & 1,654 & 10 & 16,540 & 150 & \textbf{\res{97.3}{0.2}} & \textbf{\res{99.9}{0.0}} & \textbf{\res{0.985}{0.001}} \\
    \bottomrule
  \end{tabular}\par
\end{table*}
 \end{supplementpair}

\section{Additional Retrieval Results}
\label{sec:suppl-retrieval}

\cref{tab:suppl-eeg-retrieval-stats,tab:suppl-meg-retrieval-stats} report per-subject retrieval statistics across five seeds for the 200-way benchmarks in \cref{tab:eeg-retrieval,tab:meg-retrieval} of the main paper. HiFuse delivers consistently strong and stable performance across runs and subjects: on THINGS-EEG, intra-subject top-1 accuracy exceeds 94\% for every subject (94.3\%--98.5\%), and overall cross-seed standard deviations remain at most 0.5 percentage points in both intra- and inter-subject settings. On THINGS-MEG, overall cross-seed standard deviations are likewise small (at most 0.8 percentage points), confirming the reproducibility of HiFuse across modalities.

\section{Decoding Across Training and Test Conditions}
\label{sec:suppl-decoding-conditions}

\subsection{Training Data Availability}
\label{sec:suppl-training-data}

We evaluate how intra-subject HiFuse scales with training data on THINGS-EEG under two sweeps with matched sample counts (10\%--100\% of the full set): reducing the number of images per concept (1--10 across all 1,654 concepts) or reducing the number of concepts (165--1,654 with all ten images each). All runs use a batch size of 1,024 and 2,400 optimization steps on the standard 200-way test set.

As shown in \cref{fig:suppl-training-data,tab:suppl-training-data}, HiFuse retains strong retrieval accuracy even under substantially reduced training data. With only 50\% of the samples, top-1 accuracy already reaches 91.2\% in both sweeps; at 80\%, it rises to 96.3\% (reducing images per concept) and 96.0\% (reducing concepts), closely approaching the 97.3\% full-data result. Between 20\% and 80\%, the two sweeps differ by less than one percentage point, showing that total stimulus count is the main driver in this regime. At the lowest data fraction (10\%), retaining all concepts yields a 2.6-point advantage (32.9\% vs.\ 30.3\%), highlighting the benefit of broader concept coverage when training data are scarce.

\begin{supplementpair}
\begin{figure*}
  \centering
  \includegraphics[width=0.85\linewidth]{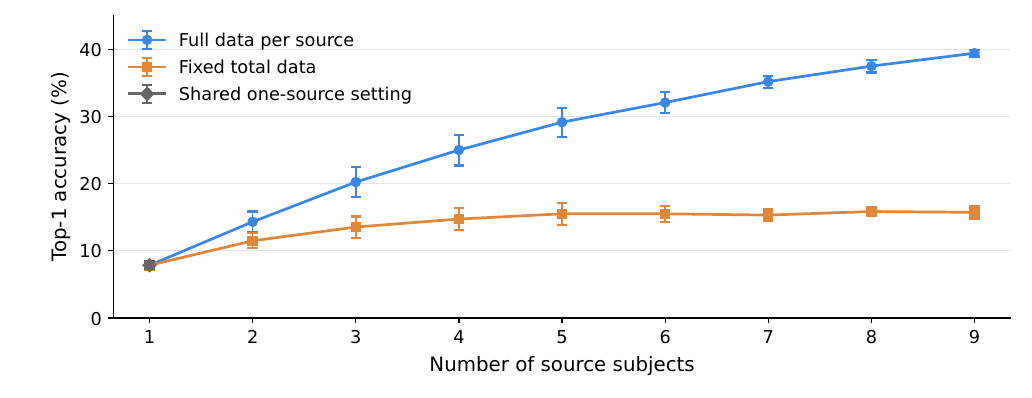}
  \caption{Inter-subject top-1 retrieval on THINGS-EEG as the number of source subjects varies, comparing full data per source (16,540 pairs per subject) with a fixed total budget (16,540 pairs covering all training images).}
  \label{fig:suppl-training-subjects}
\end{figure*}

\begin{table*}[t]
  \centering
  \caption{Inter-subject 200-way retrieval on THINGS-EEG with varying numbers of source subjects, under full data per source and a fixed total budget of 16,540 pairs (14,500 optimization steps).}
  \label{tab:suppl-training-subjects}
  \small
  \renewcommand{\arraystretch}{1.12}
  \setlength{\tabcolsep}{7pt}
  \begin{tabular}{rrrrrrr}
    \toprule
    & \multicolumn{3}{c}{Full data per source} & \multicolumn{3}{c}{Fixed total data} \\
    \cmidrule(lr){2-4}\cmidrule(lr){5-7}
    Source subjects & Total pairs & Top-1 & Top-5 & Total pairs & Top-1 & Top-5 \\
    \midrule
    1 & 16,540 & \res{7.9}{0.6} & \res{23.7}{1.9} & 16,540 & \res{7.9}{0.6} & \res{23.7}{1.9} \\
    2 & 33,080 & \res{14.3}{1.5} & \res{37.3}{2.7} & 16,540 & \res{11.5}{1.1} & \res{32.1}{2.8} \\
    3 & 49,620 & \res{20.3}{2.3} & \res{47.0}{3.5} & 16,540 & \res{13.6}{1.6} & \res{35.5}{2.4} \\
    4 & 66,160 & \res{25.0}{2.3} & \res{53.4}{3.5} & 16,540 & \res{14.7}{1.6} & \res{39.0}{3.2} \\
    5 & 82,700 & \res{29.2}{2.2} & \res{59.2}{2.6} & 16,540 & \res{15.5}{1.6} & \res{40.4}{2.7} \\
    6 & 99,240 & \res{32.1}{1.5} & \res{62.8}{2.8} & 16,540 & \res{15.5}{1.2} & \res{39.9}{2.2} \\
    7 & 115,780 & \res{35.2}{0.9} & \res{66.1}{1.9} & 16,540 & \res{15.3}{0.8} & \res{40.1}{1.7} \\
    8 & 132,320 & \res{37.5}{1.0} & \res{67.9}{1.2} & 16,540 & \textbf{\res{15.9}{0.3}} & \textbf{\res{41.6}{1.5}} \\
    9 & 148,860 & \textbf{\res{39.5}{0.5}} & \textbf{\res{70.2}{0.4}} & 16,540 & \res{15.7}{1.0} & \res{40.0}{0.6} \\
    \bottomrule
  \end{tabular}\par
\end{table*}
 \end{supplementpair}

\subsection{Number of Source Subjects}
\label{sec:suppl-training-subjects}

We analyze how inter-subject retrieval on THINGS-EEG scales with the number of source subjects in the leave-one-subject-out protocol. For each held-out target subject, we compare two regimes over nested source sets of 1--9 subjects: \emph{full data per source}, which retains all 16,540 EEG--image pairs per source (scaling total pairs from 16,540 to 148,860), and \emph{fixed total data}, which keeps a constant budget of 16,540 pairs evenly distributed across the selected sources while covering all training images. Both regimes train for 14,500 optimization steps at batch size 1,024.

As shown in \cref{fig:suppl-training-subjects,tab:suppl-training-subjects}, cross-subject generalization improves steadily as more source subjects are included. With full data per source, top-1 accuracy rises monotonically from 7.9\% with one source to 29.2\% with five and 39.5\% with nine (top-5 from 23.7\% to 70.2\%), with clear continued gains even at nine sources. Under the fixed total budget, increasing source diversity alone doubles top-1 accuracy from 7.9\% with one source to 15.9\% with eight (15.7\% with nine; top-5 from 23.7\% to 41.6\%), with the largest gains occurring over the first few sources (reaching 15.5\% at five sources) before leveling off as per-subject data shrink. Cross-subject decoding thus benefits from both greater subject diversity and larger total training volume.

\begin{supplementpair}
\begin{figure*}
  \centering
  \includegraphics[width=0.85\linewidth]{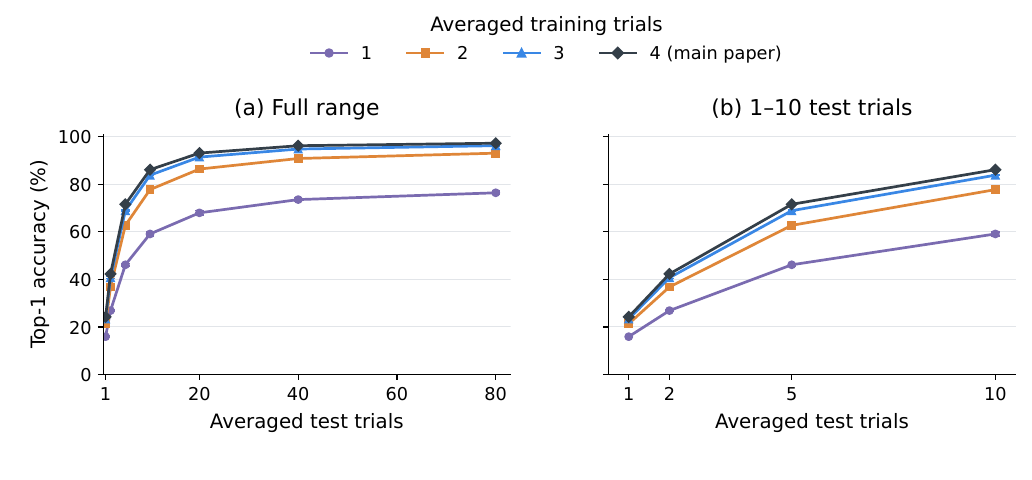}
  \caption{Joint effect of training and test trial averaging on intra-subject HiFuse on THINGS-EEG. Panel (a) shows all seven test-trial counts and panel (b) enlarges the 1--10 range; numerical values are in \cref{tab:suppl-trial-average}.}
  \label{fig:suppl-trial-average}
\end{figure*}

\begin{table*}[t]
  \centering
  \caption{Intra-subject top-1 accuracy (\%) on THINGS-EEG across numbers of averaged training and test trials.}
  \label{tab:suppl-trial-average}
  \small
  \renewcommand{\arraystretch}{1.15}
  \setlength{\tabcolsep}{5pt}
  \begin{tabular}{lccccccc}
    \toprule
    Train trials & \multicolumn{7}{c}{Test trials} \\
    \cmidrule(lr){2-8}
     & 1 & 2 & 5 & 10 & 20 & 40 & 80 \\
    \midrule
    1 & \res{15.9}{0.4} & \res{26.9}{0.2} & \res{46.1}{0.5} & \res{59.1}{0.8} & \res{68.0}{0.9} & \res{73.6}{0.8} & \res{76.4}{0.7} \\
    2 & \res{21.3}{0.2} & \res{36.8}{0.3} & \res{62.7}{0.2} & \res{77.8}{0.3} & \res{86.4}{0.3} & \res{90.9}{0.2} & \res{93.1}{0.4} \\
    3 & \res{23.3}{0.1} & \res{40.7}{0.4} & \res{68.9}{0.2} & \res{83.8}{0.1} & \res{91.5}{0.3} & \res{94.8}{0.2} & \res{96.3}{0.2} \\
    4 (main paper) & \textbf{\res{24.2}{0.2}} & \textbf{\res{42.3}{0.2}} & \textbf{\res{71.6}{0.2}} & \textbf{\res{86.2}{0.1}} & \textbf{\res{93.1}{0.2}} & \textbf{\res{96.2}{0.3}} & \textbf{\res{97.3}{0.2}} \\
    \bottomrule
  \end{tabular}\par
\end{table*}
 \end{supplementpair}

\subsection{Training and Test Trial Averaging}
\label{sec:suppl-trial-average}

We extend the test-trial analysis in \cref{fig:beyond-saturation}b of the main paper by jointly varying the number of averaged training trials (1--4) and test trials (1, 2, 5, 10, 20, 40, and 80), while keeping 16,540 training samples per subject and 2,400 optimization steps (averaging over ten random test draws per count except at 80 trials).

As shown in \cref{fig:suppl-trial-average,tab:suppl-trial-average}, averaging improves retrieval at both stages, and training-side denoising is remarkably efficient. With 80 test trials, increasing training averaging from one to just two trials boosts top-1 accuracy by 16.7 percentage points (from 76.4\% to 93.1\%), and three trials (96.3\%) nearly match the four-trial performance (97.3\%). Meanwhile, the gap between one- and four-trial training widens from 8.3 percentage points at a single test trial to 20.9 points at 80 test trials, showing that modest repetition during training yields cleaner alignment that test-time averaging alone cannot substitute.

\begin{table}[!t]
  \centering
  \caption{Intra-subject retrieval with 2,695 unseen cross-concept or same-concept distractors added to the 200 test images.}
  \label{tab:large-gallery}
  \small
  \setlength{\tabcolsep}{3pt}
  \begin{tabular}{lrlcc}
    \toprule
    Gallery & Cand. & Criterion & Top-1 & MRR \\
    \midrule
    200-way & 200 & Image & \res{97.3}{0.2} & \res{0.985}{0.001} \\
    + cross-concept & 2,895 & Image & \res{86.5}{0.4} & \res{0.914}{0.003} \\
    + same-concept & 2,895 & Image & \res{84.9}{0.7} & \res{0.905}{0.005} \\
    + same-concept & 2,895 & Concept & \res{87.9}{0.7} & \res{0.924}{0.005} \\
    \bottomrule
  \end{tabular}
\end{table}
 
\subsection{Distractor Types in an Enlarged Gallery}
\label{sec:suppl-large-gallery}

To examine how distractor composition affects large-gallery retrieval (\cref{fig:beyond-saturation}a of the main paper), we compare two matched 2,895-image galleries formed by adding 2,695 unseen THINGS images to the 200 test stimuli: \emph{same-concept distractors} from the remaining images of the 200 test concepts, and \emph{cross-concept distractors} sampled from the training concepts.

As shown in \cref{tab:large-gallery}, HiFuse maintains strong image-level accuracy under both distractor types at over 14 times the standard gallery size, achieving 86.5\% with cross-concept distractors and 84.9\% with same-concept distractors, a difference of only 1.6 percentage points. In the same-concept gallery, concept-level accuracy (accepting any image of the target concept) is 87.9\%, indicating that within-concept confusion accounts for just 3.0 percentage points and confirming that HiFuse reliably distinguishes the exact stimulus even among semantically similar candidates.

\begin{table*}[!t]
  \centering
  \caption{Retrieval accuracy (\%) of the twelve single-source baselines, their direct combinations (Ensemble and Concat), and HiFuse, corresponding to \cref{fig:single-sweep} of the main paper.}
  \label{tab:suppl-single-sources}
  \small
  \renewcommand{\arraystretch}{1.1}
  \begin{tabular}{lllcccc}
    \toprule
    & & & \multicolumn{2}{c}{Intra-subject} & \multicolumn{2}{c}{Inter-subject} \\
    \cmidrule(lr){4-5}\cmidrule(lr){6-7}
    Model & Layer & Prior & Top-1 & Top-5 & Top-1 & Top-5 \\
    \midrule
    InternViT & Intermediate & Raw & \res{95.0}{0.5} & \res{99.7}{0.1} & \res{31.0}{0.3} & \res{62.8}{0.4} \\
    InternViT & Intermediate & Gaussian blur & \res{95.0}{0.5} & \res{99.6}{0.1} & \res{30.9}{0.8} & \res{61.7}{0.7} \\
    InternViT & Intermediate & Foveated blur & \res{97.5}{0.1} & \res{99.8}{0.1} & \res{33.4}{0.5} & \res{63.8}{0.4} \\
    \addlinespace
    InternViT & Final & Raw & \res{75.5}{0.7} & \res{95.7}{0.3} & \res{25.2}{0.4} & \res{54.3}{0.7} \\
    InternViT & Final & Gaussian blur & \res{77.1}{0.6} & \res{95.5}{0.3} & \res{25.2}{0.6} & \res{54.9}{0.9} \\
    InternViT & Final & Foveated blur & \res{84.4}{0.2} & \res{97.9}{0.1} & \res{28.6}{0.6} & \res{59.3}{0.4} \\
    \addlinespace
    EVA-02 & Intermediate & Raw & \res{91.5}{0.4} & \res{99.4}{0.1} & \res{26.7}{0.3} & \res{58.4}{0.5} \\
    EVA-02 & Intermediate & Gaussian blur & \res{92.1}{0.4} & \res{99.5}{0.1} & \res{26.4}{0.7} & \res{58.5}{0.6} \\
    EVA-02 & Intermediate & Foveated blur & \res{94.8}{0.2} & \res{99.7}{0.1} & \res{29.3}{0.6} & \res{60.7}{0.6} \\
    \addlinespace
    EVA-02 & Final & Raw & \res{53.0}{0.3} & \res{83.4}{0.3} & \res{14.0}{0.1} & \res{38.2}{0.3} \\
    EVA-02 & Final & Gaussian blur & \res{56.3}{0.6} & \res{85.5}{0.3} & \res{16.3}{0.4} & \res{39.9}{0.5} \\
    EVA-02 & Final & Foveated blur & \res{60.2}{0.6} & \res{88.9}{0.4} & \res{17.3}{0.3} & \res{41.6}{0.5} \\
    \midrule
    \multicolumn{3}{l}{Ensemble} & \textbf{\res{97.7}{0.2}} & \textbf{\res{99.9}{0.0}} & \res{33.6}{0.3} & \res{66.1}{0.2} \\
    \multicolumn{3}{l}{Concat} & \res{88.5}{0.5} & \res{98.6}{0.3} & \res{37.0}{0.4} & \res{68.5}{0.7} \\
    \rowcolor{gray!12}
    \multicolumn{3}{l}{HiFuse} & \res{97.3}{0.2} & \textbf{\res{99.9}{0.0}} & \textbf{\res{39.5}{0.5}} & \textbf{\res{70.2}{0.4}} \\
    \bottomrule
  \end{tabular}
\end{table*}
 
\section{Ablations and Hyperparameter Sensitivity}
\label{sec:suppl-ablation}

\subsection{Visual Source Analysis}
\label{sec:suppl-single-sources}

\noindent\textbf{Single sources and direct combinations.} \cref{tab:suppl-single-sources} gives the full numerical results for \cref{fig:single-sweep} of the main paper, comparing all twelve single-source baselines with Ensemble (averaging scores across twelve independently trained EEG encoders) and Concat (projecting each source to 256 dimensions, concatenating, and aligning one EEG encoder). With a single EEG encoder, HiFuse closely matches Ensemble in intra-subject retrieval (97.3\% vs.\ 97.7\%) while clearly outperforming both Ensemble (33.6\%) and Concat (37.0\%) in inter-subject retrieval (39.5\%).

\begin{table*}[!t]
  \centering
  \caption{Retrieval accuracy (\%) of HiFuse when retaining a single prior, layer, or vision model.}
  \label{tab:suppl-candidate-sources}
  \small
  \renewcommand{\arraystretch}{1.15}
  \setlength{\tabcolsep}{5.5pt}
  \begin{tabular}{lllcccc}
    \toprule
    & & &
    \multicolumn{2}{c}{Intra-subject} &
    \multicolumn{2}{c}{Inter-subject} \\
    \cmidrule(lr){4-5}\cmidrule(lr){6-7}
    Model sources & Layer sources & Priors
    & Top-1 & Top-5
    & Top-1 & Top-5 \\
    \midrule
    \rowcolor{gray!12}
    Both & Both & All (full)
    & \res{97.3}{0.2} & \textbf{\res{99.9}{0.0}}
    & \textbf{\res{39.5}{0.5}} & \res{70.2}{0.4} \\
    Both & Both & Raw
    & \res{95.1}{0.4} & \res{99.8}{0.1}
    & \res{36.8}{0.8} & \res{67.5}{0.6} \\
    Both & Both & Gaussian blur
    & \res{95.9}{0.3} & \res{99.8}{0.1}
    & \res{36.8}{0.7} & \res{67.5}{0.3} \\
    Both & Both & Foveated blur
    & \res{97.6}{0.3} & \textbf{\res{99.9}{0.0}}
    & \textbf{\res{39.5}{0.8}} & \textbf{\res{70.5}{0.5}} \\
    Both & Final & All
    & \res{83.2}{1.4} & \res{97.9}{0.1}
    & \res{27.9}{0.4} & \res{59.6}{0.5} \\
    Both & Intermediate & All
    & \textbf{\res{97.9}{0.2}} & \textbf{\res{99.9}{0.0}}
    & \res{35.6}{0.6} & \res{66.6}{1.2} \\
    InternViT & Both & All
    & \res{97.3}{0.2} & \res{99.8}{0.0}
    & \res{38.8}{0.8} & \res{70.0}{0.8} \\
    EVA-02 & Both & All
    & \res{92.6}{0.1} & \res{99.4}{0.1}
    & \res{32.4}{0.7} & \res{64.3}{0.6} \\
    \bottomrule
  \end{tabular}
\end{table*}
 
\noindent\textbf{Candidates within each fusion level.} \cref{tab:suppl-candidate-sources} reports the individual single-source variants whose averages form the hierarchy ablations in \cref{tab:ablation} of the main paper, retaining one prior, layer, or vision model at a time while preserving fusion at the remaining levels. Across both settings, foveated blur is the strongest single prior, intermediate layers outperform final layers by a wide margin, and InternViT outperforms EVA-02. Combining both layers lifts inter-subject top-1 accuracy from 35.6\% to 39.5\%, and fusing both vision models outperforms either model alone across subjects (39.5\% vs.\ 38.8\% and 32.4\%).

\begin{table*}[!t]
  \centering
  \caption{Intra-subject retrieval on THINGS-EEG when replacing one fusion level ($\Delta$Top-1 in pp vs.\ Default).}
  \label{tab:suppl-visual-source-variants}
  \small
  \renewcommand{\arraystretch}{1.08}
  \setlength{\tabcolsep}{7pt}
  \begin{tabular}{llcccc}
    \toprule
    Variant & Visual source set & Sources & Top-1 & Top-5 & $\Delta$Top-1 \\
    \midrule
    Default & Original priors, layers, and models & 12
    & \textbf{\res{97.3}{0.2}} & \textbf{\res{99.9}{0.0}} & --- \\
    Prior & Four NeuroBridge priors & 16
    & \textbf{\res{97.3}{0.2}} & \textbf{\res{99.9}{0.1}} & \textbf{+0.05} \\
    Layer & Uniform grid + final & 24
    & \res{96.7}{0.4} & \res{99.8}{0.1} & $-0.57$ \\
    Model & InternViT + CLIP ViT-H/14 & 12
    & \textbf{\res{97.3}{0.2}} & \textbf{\res{99.9}{0.0}} & $-0.03$ \\
    \bottomrule
  \end{tabular}
\end{table*}
 
\begin{figure*}[!t]
  \centering
  \includegraphics[width=0.85\linewidth]{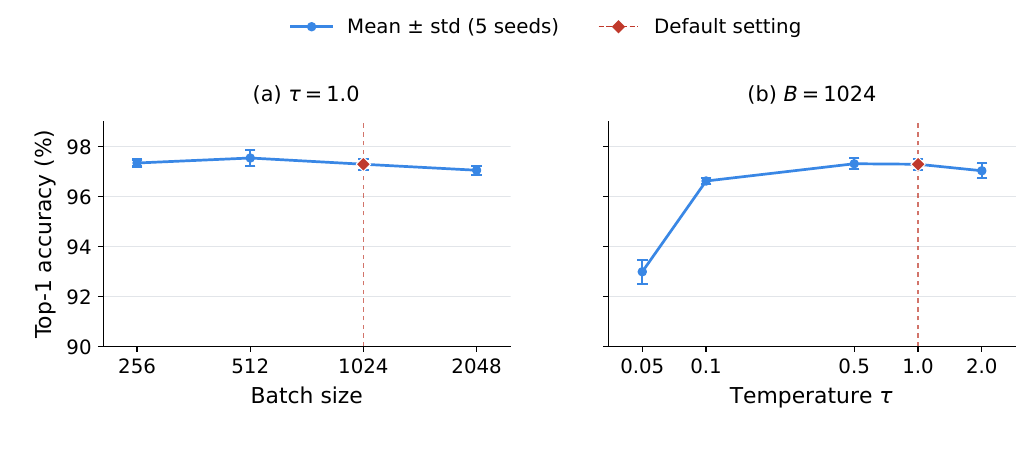}
  \caption{Sensitivity of intra-subject HiFuse on THINGS-EEG to (a)~batch size ($\tau=1.0$) and (b)~temperature ($B=1024$); numerical values are in \cref{tab:suppl-hyperparameters}.}
  \label{fig:suppl-hyperparameters}
\end{figure*}

\noindent\textbf{Alternative visual sources.} To verify that HiFuse does not rely on a specific set of visual sources, we replace one fusion level at a time in intra-subject decoding while keeping all fusion rules and hyperparameters unchanged: (i)~replacing the priors with the four image transformations of NeuroBridge~\cite{zhang2026neurobridge} (Gaussian blur, Gaussian noise, low resolution, and mosaic); (ii)~replacing the selected intermediate layer with a uniform depth grid at 25\%, 50\%, and 75\% of model depth (layers 11, 23, and 34 for InternViT; 16, 32, and 48 for EVA-02) fused with the final embedding; and (iii)~replacing EVA-02 with CLIP ViT-H/14~\cite{cherti2023reproducible} (layer 11 and final embedding). As shown in \cref{tab:suppl-visual-source-variants}, replacing the priors or the second vision model matches the default 97.3\% top-1 accuracy, and even replacing curated intermediate layers with an uncurated uniform grid reaches 96.7\% top-1 and 99.8\% top-5, demonstrating strong robustness to the choice of visual sources.

\begin{table}[!t]
  \centering
  \caption{Aggregation strategies at each fusion level (only the named stage is varied). $^{\dagger}$\,Intra-subject default; $^{\ddagger}$\,inter-subject default.}
  \label{tab:suppl-fusion-aggregation}
  \small
  \renewcommand{\arraystretch}{1.15}
  \setlength{\tabcolsep}{2.5pt}
  \begin{tabular}{@{}lcccc@{}}
    \toprule
    &
    \multicolumn{2}{c}{Intra-subject} &
    \multicolumn{2}{c}{Inter-subject} \\
    \cmidrule(lr){2-3}\cmidrule(lr){4-5}
    Aggregation
    & Top-1 & Top-5
    & Top-1 & Top-5 \\
    \midrule
    \multicolumn{5}{@{}l}{\textbf{Prior fusion}} \\
    Mean
    & \res{97.0}{0.4} & \res{99.8}{0.1}
    & \res{38.9}{0.6} & \res{69.8}{0.4} \\
    Element-wise weighting
    & \res{97.1}{0.2} & \textbf{\res{99.9}{0.0}}
    & \res{39.0}{0.7} & \res{69.9}{0.5} \\
    Scalar weighting$^{\dagger\ddagger}$
    & \textbf{\res{97.3}{0.2}} & \textbf{\res{99.9}{0.0}}
    & \textbf{\res{39.5}{0.5}}
    & \textbf{\res{70.2}{0.4}} \\
    \addlinespace
    \multicolumn{5}{@{}l}{\textbf{Layer fusion}} \\
    Mean
    & \res{97.3}{0.3} & \res{99.8}{0.0}
    & \res{39.0}{0.5} & \res{69.9}{0.4} \\
    Element-wise weighting
    & \textbf{\res{97.4}{0.2}}
    & \textbf{\res{99.9}{0.1}}
    & \res{38.8}{0.6}
    & \textbf{\res{70.4}{0.4}} \\
    Scalar weighting$^{\dagger}$
    & \res{97.3}{0.2} & \textbf{\res{99.9}{0.0}}
    & \res{38.8}{0.6} & \res{69.7}{0.5} \\
    Attention$^{\ddagger}$
    & \res{94.1}{1.4} & \res{99.5}{0.3}
    & \textbf{\res{39.5}{0.5}} & \res{70.2}{0.4} \\
    \addlinespace
    \multicolumn{5}{@{}l}{\textbf{Model score fusion}} \\
    Mean
    & \res{97.2}{0.5} & \res{99.8}{0.1}
    & \res{39.0}{0.4} & \res{69.9}{0.4} \\
    Scalar weighting$^{\dagger\ddagger}$
    & \textbf{\res{97.3}{0.2}} & \textbf{\res{99.9}{0.0}}
    & \textbf{\res{39.5}{0.5}}
    & \textbf{\res{70.2}{0.4}} \\
    \bottomrule
  \end{tabular}
\end{table}
\begin{table}[!t]
  \centering
  \caption{Intra-subject retrieval across EEG encoders (Single: raw final-layer InternViT; BVE: default).}
  \label{tab:suppl-eeg-encoders}
  \small
  \renewcommand{\arraystretch}{1.1}
  \setlength{\tabcolsep}{3.5pt}
  \begin{tabular}{lcccc}
    \toprule
    & \multicolumn{2}{c}{Single} & \multicolumn{2}{c}{HiFuse} \\
    \cmidrule(lr){2-3}\cmidrule(lr){4-5}
    EEG encoder & Top-1 & Top-5 & Top-1 & Top-5 \\
    \midrule
    BVE & \textbf{\res{75.5}{0.7}} & \textbf{\res{95.7}{0.3}}
    & \textbf{\res{97.3}{0.2}} & \textbf{\res{99.9}{0.0}} \\
    TSConv & \res{67.2}{0.5} & \res{92.0}{0.6}
    & \res{90.2}{0.6} & \res{99.1}{0.2} \\
    ATM & \res{71.7}{1.5} & \res{94.0}{0.6}
    & \res{93.1}{0.6} & \res{99.5}{0.1} \\
    EEGProject & \res{53.8}{0.6} & \res{83.8}{0.3}
    & \res{79.8}{0.8} & \res{97.1}{0.3} \\
    \bottomrule
  \end{tabular}
\end{table}
\begin{table}[!t]
  \centering
  \caption{Sensitivity to batch size ($\tau=1.0$) and temperature ($B=1024$). $^{\dagger}$\,Default.}
  \label{tab:suppl-hyperparameters}
  \small
  \renewcommand{\arraystretch}{1.06}
  \setlength{\tabcolsep}{5pt}
  \begin{tabular}{@{}lrccc@{}}
    \toprule
    Parameter & Value & Top-1 & Top-5 & MRR \\
    \midrule
    \multirow{4}{*}{\begin{tabular}[c]{@{}l@{}}Batch\\size\end{tabular}} & 256 & \res{97.3}{0.1} & \textbf{\res{99.9}{0.1}} & \res{0.985}{0.001} \\
     & 512 & \textbf{\res{97.5}{0.3}} & \textbf{\res{99.9}{0.0}} & \textbf{\res{0.986}{0.002}} \\
     & 1024$^{\dagger}$ & \res{97.3}{0.2} & \textbf{\res{99.9}{0.0}} & \res{0.985}{0.001} \\
     & 2048 & \res{97.1}{0.2} & \res{99.8}{0.1} & \res{0.984}{0.001} \\
    \midrule
    \multirow{5}{*}{$\tau$} & 0.05 & \res{93.0}{0.5} & \res{99.6}{0.2} & \res{0.960}{0.003} \\
     & 0.1 & \res{96.6}{0.1} & \res{99.8}{0.1} & \res{0.981}{0.000} \\
     & 0.5 & \textbf{\res{97.3}{0.2}} & \textbf{\res{99.9}{0.1}} & \textbf{\res{0.985}{0.001}} \\
     & 1.0$^{\dagger}$ & \textbf{\res{97.3}{0.2}} & \textbf{\res{99.9}{0.0}} & \textbf{\res{0.985}{0.001}} \\
     & 2.0 & \res{97.0}{0.3} & \textbf{\res{99.9}{0.1}} & \res{0.984}{0.001} \\
    \bottomrule
  \end{tabular}
\end{table}
 
\begin{figure*}[!t]
  \centering
  \includegraphics[width=\linewidth]{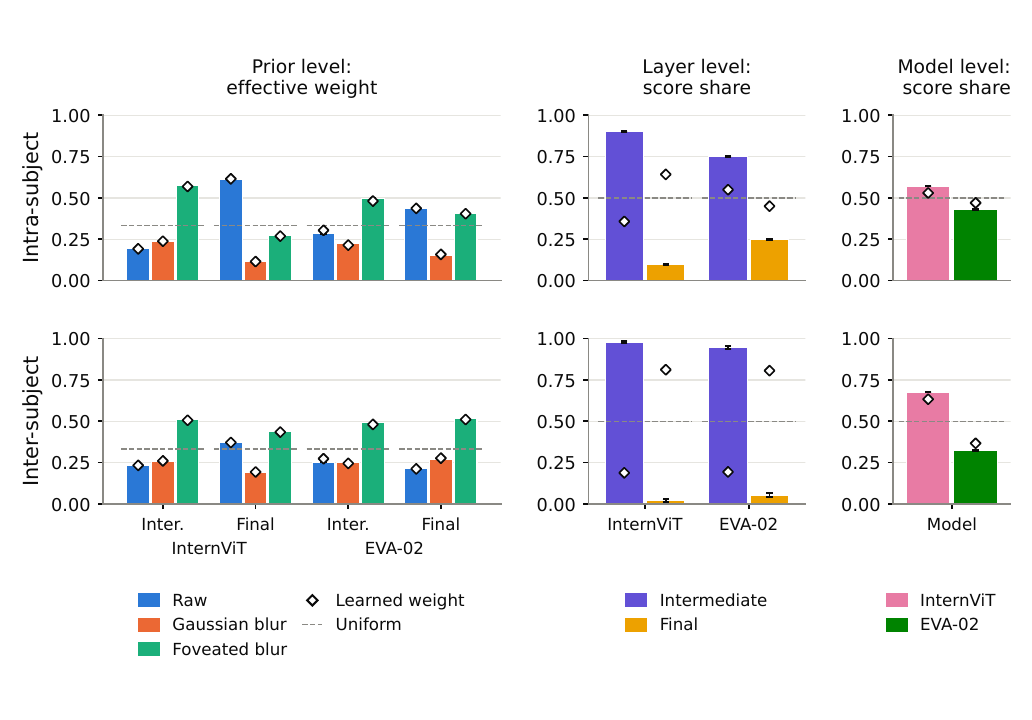}
  \caption{Fusion weights and score contributions of HiFuse in intra-subject (top) and inter-subject (bottom) retrieval, showing effective prior weights (learned weight $\times$ feature norm), layer shares within each branch, and model shares in the final score. Diamonds mark learned weights (test-image means for inter-subject layer attention).}
  \label{fig:suppl-fusion-contribution}
\end{figure*}

\subsection{Aggregation Strategies}
\label{sec:suppl-fusion-aggregation}

\cref{tab:suppl-fusion-aggregation} compares aggregation strategies at each fusion level while holding the others fixed. Learned aggregation achieves the highest or tied-highest accuracy at every stage: scalar weighting is optimal for prior and model score fusion (97.3\% / 39.5\%), while at the layer level it performs strongly intra-subject (97.3\%, comparable to element-wise weighting at 97.4\%) and layer attention leads inter-subject (39.5\% vs.\ 38.8\%--39.0\%). Replacing learned weighting with a mean at any single level lowers inter-subject accuracy by only 0.5--0.6 points, whereas replacing all three levels causes a 1.6-point drop (\cref{tab:ablation} of the main paper), confirming the cumulative benefit of learned aggregation across fusion levels.

\subsection{EEG Encoder Variants}
\label{sec:suppl-eeg-encoders}

To assess compatibility across neural backbones, we pair HiFuse with four EEG encoders, namely BVE~\cite{liu2026blurfusion} (default), TSConv~\cite{song2024nice}, ATM~\cite{li2024atm}, and EEGProject~\cite{wu2025ubp}, spanning convolutional, Transformer, and MLP designs, each compared against a Single baseline aligned to raw final-layer InternViT features (learning rate $10^{-3}$ for BVE; $10^{-4}$ for others). As shown in \cref{tab:suppl-eeg-encoders}, HiFuse boosts top-1 accuracy by 21.4--26.0 percentage points across all four architectures (e.g., 71.7\% to 93.1\% on ATM and 67.2\% to 90.2\% on TSConv), showing reliable transfer across EEG backbones.

\subsection{Hyperparameter Sensitivity}
\label{sec:suppl-hyperparameters}

HiFuse is stable across both batch size and contrastive temperature. Varying batch size from 256 to 2,048 ($\tau=1.0$) and temperature from 0.05 to 2.0 ($B=1024$) over 150 epochs (\cref{fig:suppl-hyperparameters,tab:suppl-hyperparameters}), top-1 accuracy stays within 97.1\%--97.5\% across all batch sizes and 97.0\%--97.3\% across moderate temperatures ($\tau\in[0.5, 2.0]$). Even at $\tau=0.05$, top-5 accuracy remains 99.6\% (top-1 93.0\%), confirming robustness across a wide hyperparameter range.

\begin{figure*}[!t]
  \centering
  \includegraphics[width=0.85\linewidth]{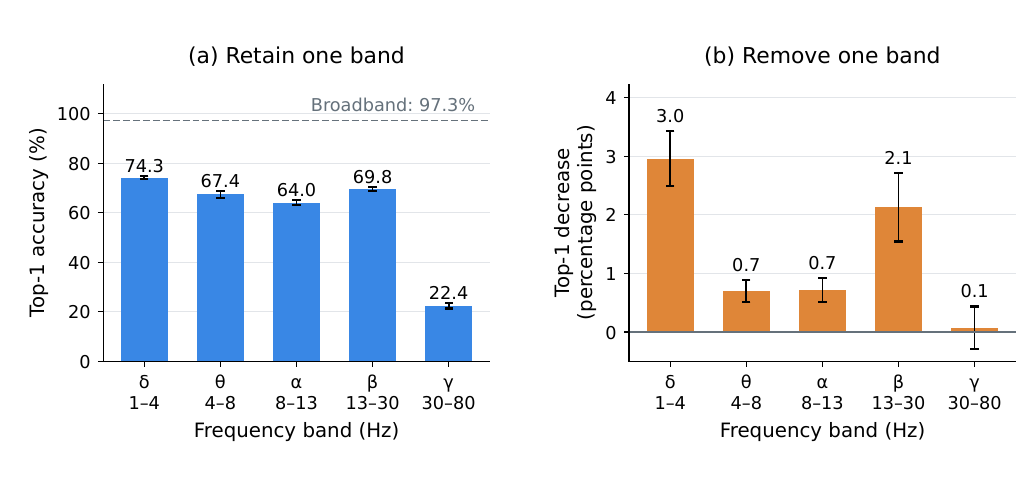}
  \caption{Frequency-band analysis of intra-subject HiFuse on THINGS-EEG: (a)~top-1 accuracy when retaining one band (dashed line: 97.3\% broadband baseline) and (b)~top-1 decrease when removing one band.}
  \label{fig:suppl-frequency-band}
\end{figure*}

\section{Fusion and EEG Signal Analyses}
\label{sec:suppl-fusion-eeg-analyses}

\subsection{Fusion Weights and Score Contributions}
\label{sec:suppl-fusion-contribution}

\noindent\textbf{Contribution measure.} To quantify each source's decision impact in \cref{fig:fusion-contribution} of the main paper, we decompose the fused score into one term per vision model and layer. Letting $\widetilde{\mathbf{h}}_{n,\ell}=\operatorname{norm}(g_{n,\ell}(\mathbf{u}_{n,\ell}))$ and $\mathbf{r}_n=\sum_{\ell}\beta_{n,\ell}\widetilde{\mathbf{h}}_{n,\ell}$, the term
\begin{equation}
  T_{n,\ell}=\gamma_n\beta_{n,\ell}
  \frac{\mathbf{e}_n^{\top}\widetilde{\mathbf{h}}_{n,\ell}}{\lVert\mathbf{r}_n\rVert_2}
  \label{eq:suppl-term}
\end{equation}
satisfies $S=\sum_{n,\ell}T_{n,\ell}$ exactly. For each EEG query, its contribution is defined as the share of score variance across the 200 test images:
\begin{equation}
  C_{n,\ell}=\frac{\operatorname{Cov}(T_{n,\ell},S)}{\operatorname{Var}(S)},
  \label{eq:suppl-contrib}
\end{equation}
which sums to one across all $(n,\ell)$ terms; a model's contribution is the sum over its layers, and branch-level layer shares in \cref{fig:suppl-fusion-contribution} replace $S$ with that branch's weighted score. Contributions are averaged over queries, subjects, and five seeds. Because prior fusion precedes the non-linear layer adapter, we evaluate priors via their scale-adjusted effective weights $\alpha_{n,\ell,k}\,\mathbb{E}\lVert\mathbf{h}_{n,\ell,k}\rVert_2$ (expectation over test images), normalized to sum to one at each node.

\noindent\textbf{Weights and contributions.} \cref{fig:suppl-fusion-contribution} contrasts raw learned weights with effective prior weights and score contributions. Raw weights alone can mask actual decision impact: in inter-subject retrieval, final-layer weights reach about 0.81 in both branches while contributing only 3.1\% combined (1.9\% and 1.2\%). Variance-based contributions instead show that intermediate layers dominate, accounting for 84.7\% of the final score intra-subject and 96.9\% inter-subject, and concentrate further across subjects (InternViT intermediate: 51.3\% to 65.8\%; InternViT overall: 57.1\% to 67.7\%). At the prior level, effective weights favor foveated blur at all four inter-subject nodes, and favor foveated blur at intermediate layers versus raw images at final layers intra-subject.

\begin{table}[!t]
  \centering
  \caption{Frequency-band analysis on THINGS-EEG (Only retains / Drop removes one band; decrease in pp vs.\ 97.3\% broadband).}
  \label{tab:suppl-frequency-band}
  \small
  \renewcommand{\arraystretch}{1.15}
  \setlength{\tabcolsep}{2pt}
  \begin{tabular}{@{}lccccc@{}}
    \toprule
    Band (Hz) & \multicolumn{2}{c}{Only} & \multicolumn{2}{c}{Drop} & Top-1 decrease \\
    \cmidrule(lr){2-3}\cmidrule(lr){4-5}
     & Top-1 & Top-5 & Top-1 & Top-5 & (pp) \\
    \midrule
    $\delta$ (1--4) & \textbf{\res{74.3}{0.6}} & \textbf{\res{95.5}{0.3}} & \res{94.3}{0.3} & \res{99.6}{0.1} & \textbf{\res{3.0}{0.5}} \\
    $\theta$ (4--8) & \res{67.4}{1.3} & \res{91.2}{0.7} & \res{96.6}{0.2} & \res{99.7}{0.0} & \res{0.7}{0.2} \\
    $\alpha$ (8--13) & \res{64.0}{1.0} & \res{89.9}{0.3} & \res{96.6}{0.3} & \res{99.8}{0.1} & \res{0.7}{0.2} \\
    $\beta$ (13--30) & \res{69.8}{0.8} & \res{91.9}{0.2} & \res{95.2}{0.4} & \res{99.7}{0.1} & \res{2.1}{0.6} \\
    $\gamma$ (30--80) & \res{22.4}{1.1} & \res{49.7}{1.9} & \textbf{\res{97.2}{0.3}} & \textbf{\res{99.9}{0.0}} & \res{0.1}{0.4} \\
    \bottomrule
  \end{tabular}\par
\end{table}
 
\subsection{Frequency-Band Analysis}
\label{sec:suppl-frequency-band}

Extending \cref{fig:region-time} of the main paper to the spectral domain, we evaluate intra-subject HiFuse across five canonical EEG bands: $\delta$ (1--4\,Hz), $\theta$ (4--8\,Hz), $\alpha$ (8--13\,Hz), $\beta$ (13--30\,Hz), and $\gamma$ (30--80\,Hz). Each band is isolated (\emph{Only}) or removed (\emph{Drop}) with zero-phase fourth-order Butterworth filtering before standard epoching and broadband whitening, retraining HiFuse on all 63 channels.

As shown in \cref{fig:suppl-frequency-band,tab:suppl-frequency-band}, every sub-$\gamma$ band independently supports strong retrieval, with 74.3\% ($\delta$), 69.8\% ($\beta$), 67.4\% ($\theta$), and 64.0\% ($\alpha$), while broadband input reaches 97.3\%, showing complementary spectral cues. Band removal confirms $\delta$ ($-3.0$ pp) and $\beta$ ($-2.1$ pp) as the primary contributors, followed by $\theta$ and $\alpha$ ($-0.7$ pp each). In contrast, $\gamma$ alone reaches 22.4\% ($-0.1$ pp when dropped), likely because trial averaging attenuates non-phase-locked high-frequency activity.

\section{Qualitative Results}
\label{sec:suppl-qualitative}

\cref{fig:suppl-qualitative-retrieval,fig:suppl-qualitative-large-gallery,fig:suppl-qualitative-classification,fig:suppl-qualitative-reconstruction} show random qualitative examples for intra-subject decoding on subject 8, using the same checkpoints as \cref{fig:qualitative} of the main paper and a single fixed permutation of the 200 test stimuli (seed 2026; numbers denote test stimulus indices, and green outlines mark the ground-truth target). Across these examples, HiFuse reliably ranks the exact target first in both 200-way (outperforming SAMGA) and 9,567-way retrieval, predicts semantically coherent top-5 concepts in zero-shot classification, and reconstructs object identity, shape, and color more faithfully than BrainHIVE.

\clearpage
\endgroup
\onecolumn

\begin{figure}[p]
  \centering
  \includegraphics[width=\linewidth]{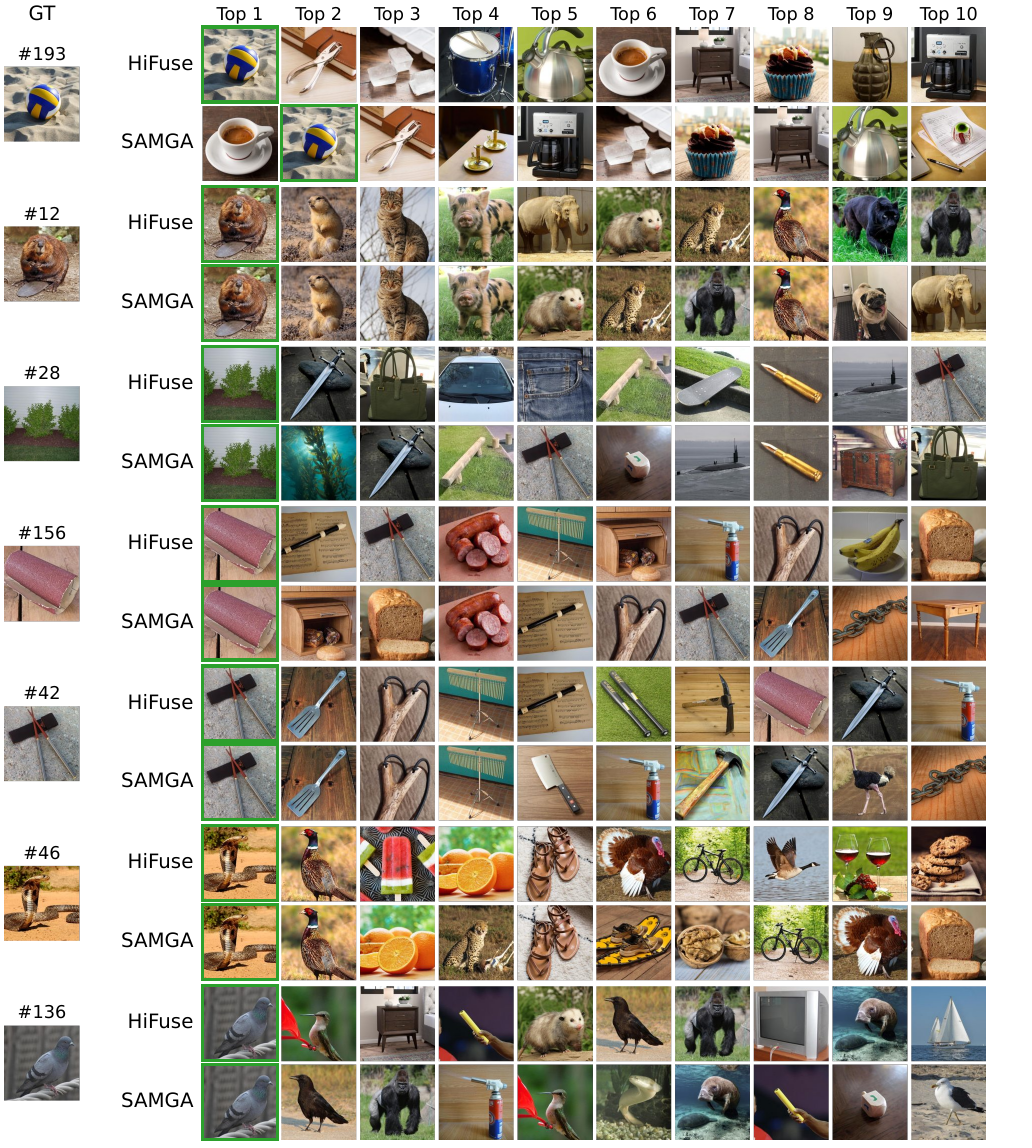}
  \caption{Random 200-way retrieval examples (first 7 stimuli), comparing the top-10 retrievals of HiFuse and SAMGA against the ground truth (GT).}
  \label{fig:suppl-qualitative-retrieval}
\end{figure}

\clearpage
\begin{figure}[p]
  \centering
  \includegraphics[width=\linewidth]{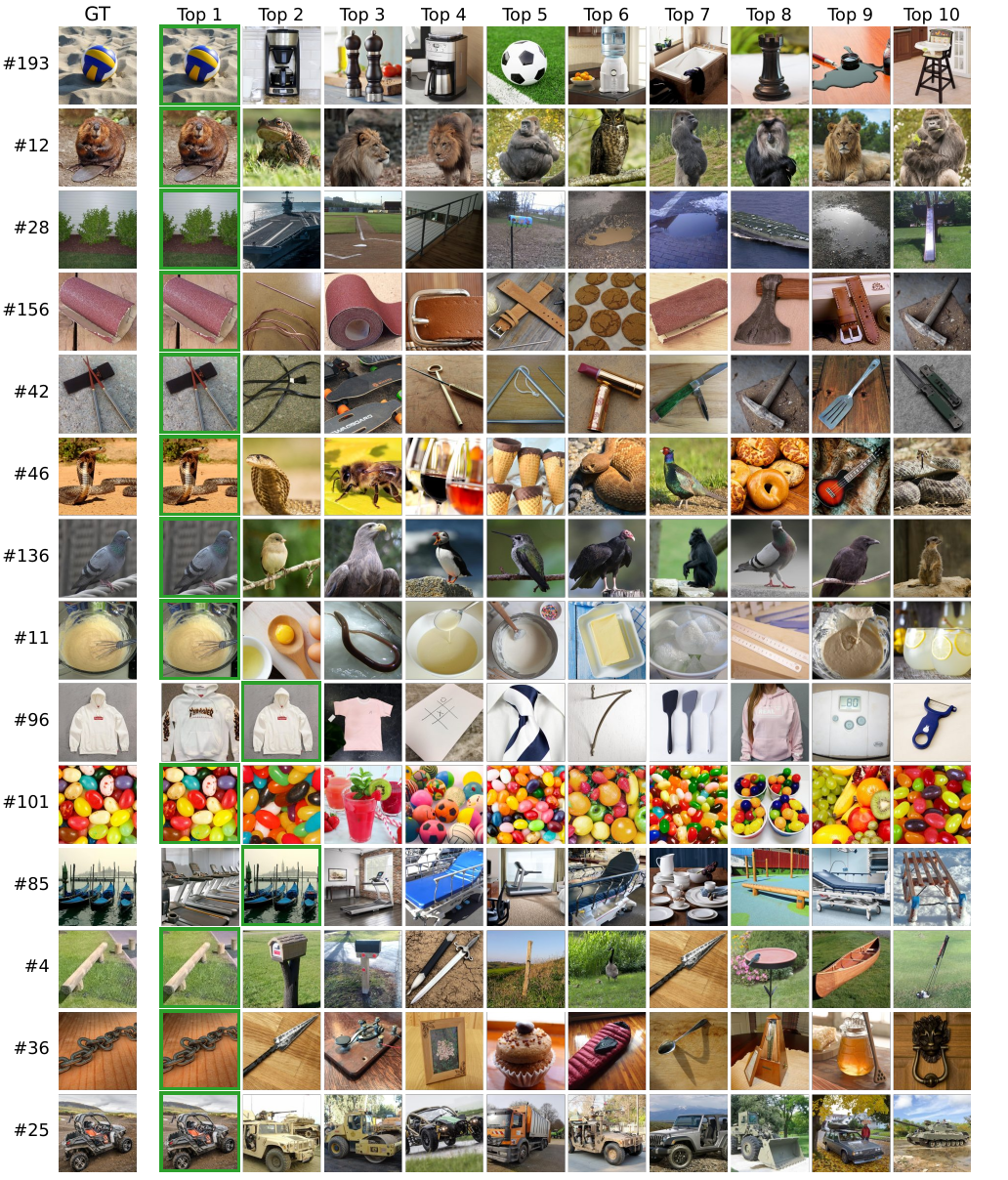}
  \caption{Random 9,567-way full-gallery retrieval examples by HiFuse (first 14 stimuli), where other photographs of the same concept serve as distractors.}
  \label{fig:suppl-qualitative-large-gallery}
\end{figure}

\clearpage
\begin{figure}[p]
  \centering
  \includegraphics[width=\linewidth]{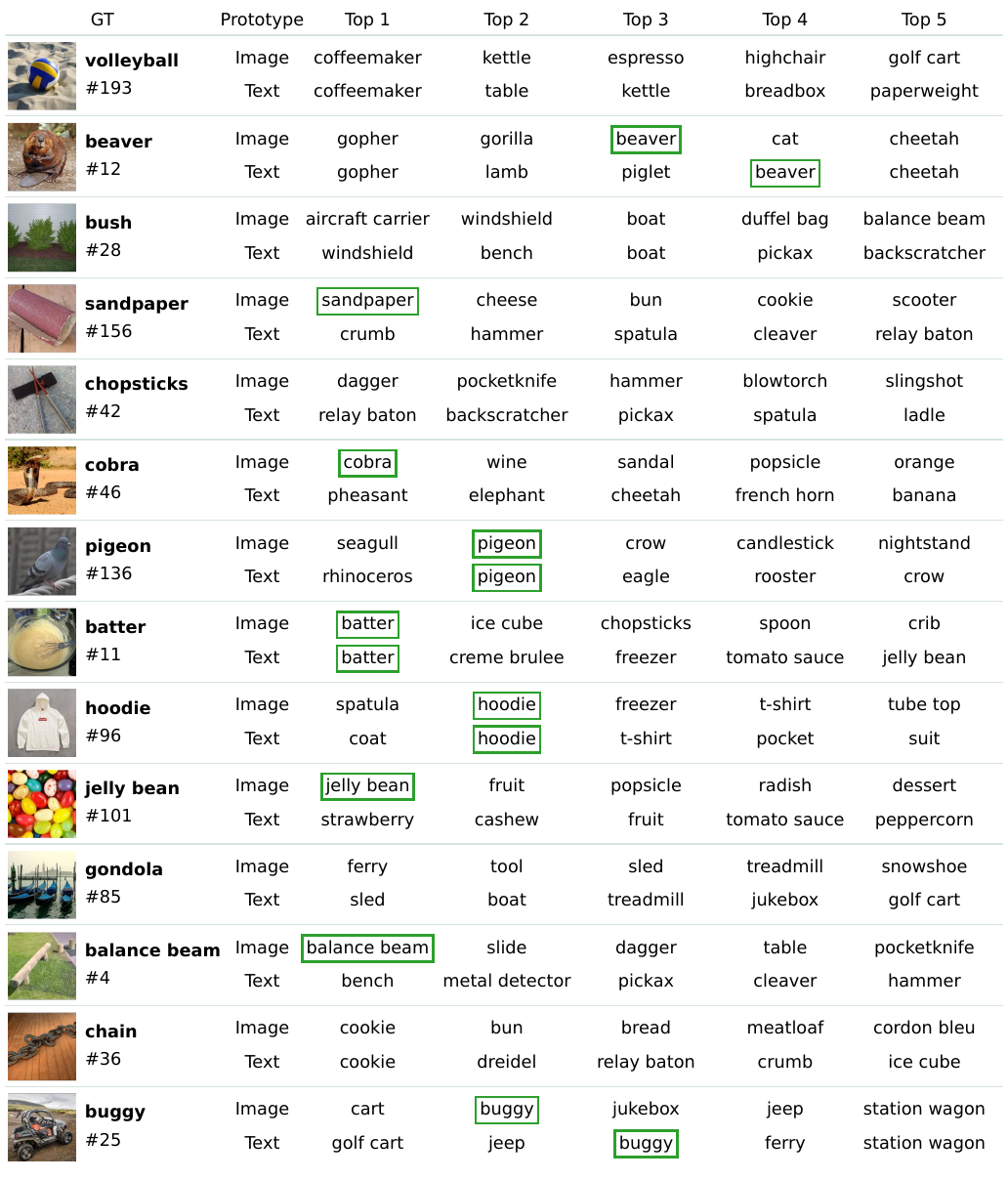}
  \caption{Random 200-way zero-shot classification examples by HiFuse (first 14 stimuli), showing the top-5 predicted concepts using image and text prototypes.}
  \label{fig:suppl-qualitative-classification}
\end{figure}

\clearpage
\begin{figure}[p]
  \centering
  \includegraphics[width=\linewidth]{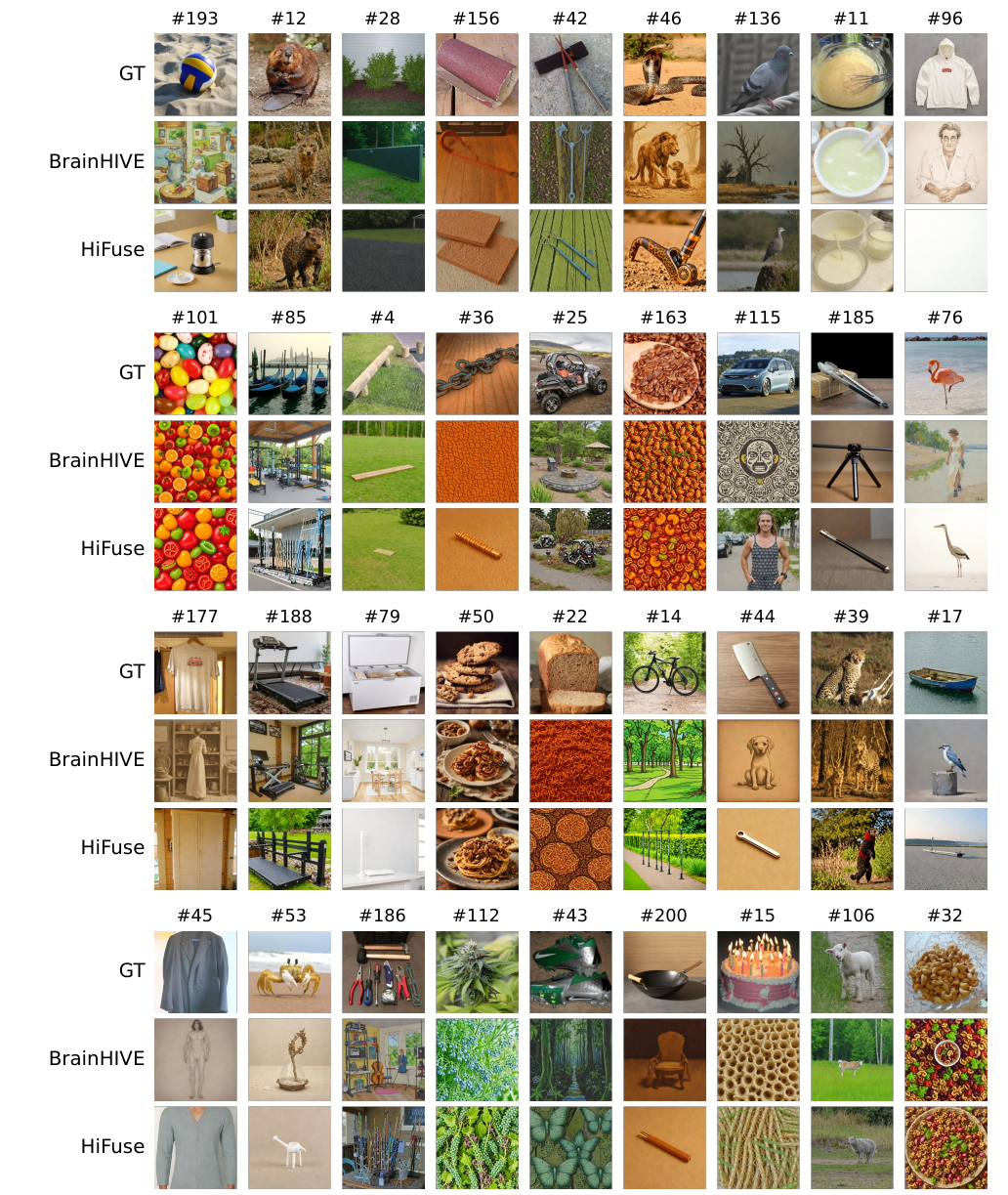}
  \caption{Random reconstruction examples (first 36 stimuli), comparing GT, BrainHIVE, and HiFuse (sixth generated sample).}
  \label{fig:suppl-qualitative-reconstruction}
\end{figure}
 
\end{document}